# Screening tables as supervision: a contemporary reaction benchmark and data-efficient condition recommendation

Lingli Ge[1,2,3], Fangyuan Li[4,3], Wei Liu[1,3], Pingsen Shi[5], Zi Wang[1], Hao Wei[1,*], Jiang Wu[2,*] & Yuqiang Li[2,*]

[1]National Key Laboratory of Advanced Micro and Nano Manufacture Technology, School of Integrated Circuits, Shanghai Jiao Tong University, Shanghai 200240, China. [2]Shanghai Artificial Intelligence Laboratory, Shanghai, China. [3]Shanghai Innovation Institute, Shanghai, China. [4]Harbin Institute of Technology, Harbin, China. [5]Wuhan University, Wuhan, China. [*]Corresponding authors (in order): Yuqiang Li (liyuqiang@pjlab.org.cn); Jiang Wu (wujiang@pjlab.org.cn); Hao Wei (haowei@sjtu.edu.cn).

November 2026

## Abstract

Organic chemistry is inherently a comparative science: reactivity is understood less from single outcomes than from how alternatives perform under a shared context. Screening tables preserve this structure by fixing a reaction while measuring competing conditions, including zero-yield failures, yet this rich source of empirical contrast remains largely untapped by AI. To bridge this gap, we introduce RxnScope, a four-task benchmark reconstructed exclusively from journal articles published in 2026, linking reactions directly to their screening tables. Evaluation reveals a fundamental divide: while leading models largely recover structure-constrained atomic correspondence, product prediction, retrosynthesis, and condition recommendation remain substantially open. To harness the predictive power of these empirical contrasts, we develop SCORank, which treats condition recommendation as contextual ranking. Rather than relying on fixed reagent vocabularies, SCORank prioritises candidates from any open-ended list. Across open-weight models, screening supervision outweighs parameter scale, enabling a compact model to match proprietary frontier models in top-three recommendations and outperform specialist predictors in accuracy and coverage. Ultimately, screening tables make the literature’s experimental priorities directly learnable, pointing toward a new paradigm for data-efficient chemical discovery.

## Introduction

New reactions and catalytic methods continuously expand the repertoire of organic synthesis, enabling the construction of complex molecules for drug discovery and functional materials; metathesis, cross-coupling and click chemistry exemplify advances recognised by Nobel Prizes in Chemistry[1]. Such methods are established comparatively: their developers weigh alternative catalysts, reagents and reaction parameters against one another under a shared transformation, and later users inherit these comparisons when choosing a procedure. To accelerate synthetic planning, artificial intelligence (AI) is increasingly used to predict reactions, plan synthetic routes and recommend experimental conditions[2–6]. Among these tasks, condition recommendation sits closest to the bench, because it determines how a planned reaction is run, and is inherently comparative, because changing a catalyst, reagent, solvent or temperature can alter the outcome[7,8]. Yet existing condition predictors—such as Gao’s model, Parrot, Reacon and QUARC—primarily learn to recover the single condition components or procedures that papers report[6,9–12]. A reported procedure records which condition was chosen, not how it performed against the alternatives that were tried, even though that contrast defines a condition’s utility. Models trained solely on reported procedures may therefore capture literature popularity trends rather than measured performance[13]; learning true condition utility requires competing alternatives and their measured outcomes to be kept together under a shared context.

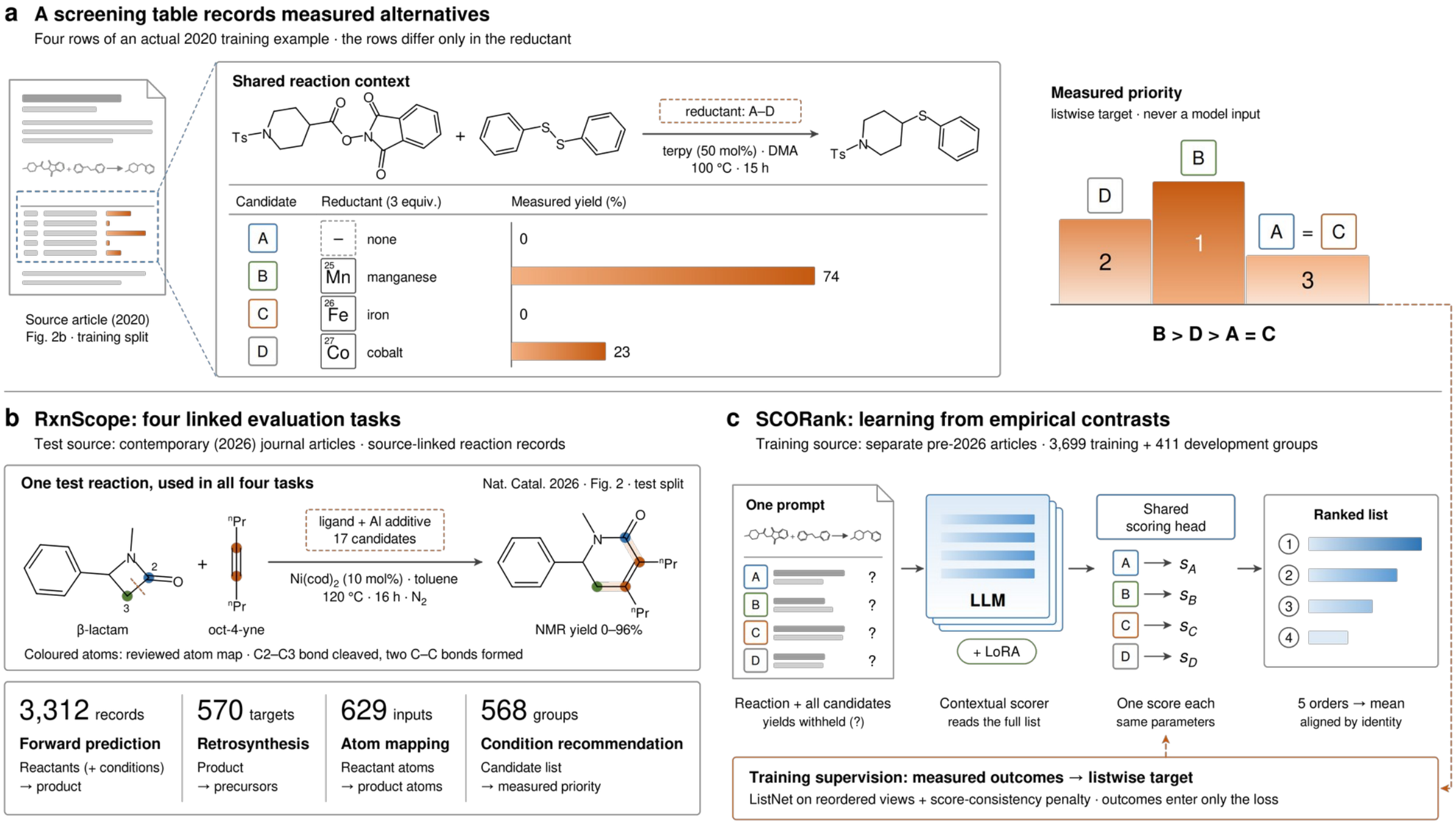

**Figure 1. Screening tables turn literature comparisons into a contemporary benchmark and condition-recommendation supervision.** **a**, A literature screening table holds one reaction fixed while comparing competing conditions and recording yields, including zero-yield failures, to define a relative priority target (2020 example[14]). **b**, RxnScope links contemporary (2026) screening tables to their source reactions across four evaluation tasks (illustrated by a Ni–Al-catalysed annulation[15]). **c**, SCORank reads a reaction and its full candidate list with yields withheld, scoring all options jointly across five orders to rank the best candidates first.

In the chemical literature, screening tables preserve exactly this comparative structure. Each table fixes one reaction while reporting measured outcomes for competing conditions, including low- and zero-yield failures that are otherwise seldom published[16,17], with the shared procedure and footnotes defining the experimental context (Fig. 1a). Recent outcome-aware methods have begun to show the value of supervision beyond single reported procedures: 2S-DNN builds yield-derived lists from Reaxys records supplemented with sampled, unmeasured combinations assigned zero relevance; LabelRanking ranks predefined condition labels within fixed experimental systems; and Chemma-RC, a text-augmented multimodal large language model (LLM), predicts conditions on high-throughput experimentation datasets[18–20]. Literature screening tables offer a complementary, continually growing source of empirical contrast—yet this resource remains largely untapped by AI. Within each table, alternatives are measured against a shared procedure, whereas across papers the reactions, candidate sets and condition fields vary widely. Harnessing this source therefore poses two linked challenges: the comparisons must first be reconstructed by uniting reaction structures, shared procedures, footnotes and row-level edits[21,22], and a single model must then learn across candidate lists and condition fields that change from paper to paper. Our earlier RxnOptBench used such tables solely to evaluate condition recommendation by LLMs[23], leaving them unlinked from broader reaction tasks and unused for training. Here we ask whether reconstructed literature contrasts can bridge this gap—serving both as a contemporary multitask benchmark and as direct supervision for practical condition recommendation.

To bridge this gap on the evaluation side, we first introduce RxnScope (Fig. 1b), a four-task benchmark reconstructed exclusively from journal articles published in 2026 that links reactions directly to their screening tables. Building on public reaction databases[24–26] and resources connecting structural and condition tasks[27,28], RxnScope evaluates forward prediction, single-step retrosynthesis, atom mapping and condition recommendation on shared reaction records: the structural tasks test recovery of products, precursors and atomic correspondence, whereas the condition task tests whether a model orders measured alternatives as experiments did. Evaluating on newly published chemistry is essential because reaction models can exploit historical biases and lose accuracy on unfamiliar transformations[29,30]. Because screening tables accompany newly reported methods, RxnScope tracks synthetic chemistry as it evolves—spanning light-driven, electrochemical and enzyme-catalysed reactions, with single-step reactions forming multiple bond types (such as C–C alongside C–N or C–O) occurring 20 times as often as in the widely used USPTO-50K test set[31] (22.82% versus 1.14%). Evaluating frontier and specialist models on this contemporary chemistry reveals a fundamental divide: whereas leading models largely recover structure-constrained atomic correspondence (>96% reaction-centre agreement), product prediction, retrosynthesis and condition recommendation remain substantially open.

To address this condition-recommendation bottleneck and harness the predictive power of empirical contrasts, we develop SCORank, which treats condition recommendation as contextual ranking (Fig. 1c). Rather than relying on fixed reagent vocabularies or scoring each candidate in isolation, SCORank reads the reaction context together with any open-ended list of competing conditions so that each candidate’s score depends on all presented alternatives, prioritising the most promising candidates for laboratory testing. An LLM with low-rank adaptation (LoRA)[32] and one shared scoring head are trained jointly on relative experimental outcomes, allowing a single model to learn across papers whose candidate sets and condition fields differ. Measured outcomes never enter the inputs, while training on shuffled candidate orders paired with score averaging at inference reduces order sensitivity. Trained on a separate collection of 3,699 pre-2026 screening groups (with no test paper used in training), SCORank shows that screening supervision outweighs parameter scale across eight open-weight backbones (0.8 to 14 billion parameters), improving all five ranking metrics on every backbone and narrowing inter-backbone spread by 82–92%. On the 568 test groups, the compact Qwen3-8B[33] model reaches 79.87% Top-3 accuracy and 2.84 Regret@3; in a controlled ablation under the same training budget, matched SCORank runs reach 79.81% and 2.86 versus 59.57% and 7.51 for independent-candidate regression, while full-context regression reaches 77.70% and 3.04—identifying complete candidate context as the principal driver of improvement. Across these contemporary tables, this compact model matches proprietary frontier LLMs in top-three recommendations and outperforms eight published specialist predictors in both accuracy and coverage. Ultimately, these results make the literature’s experimental priorities directly learnable, pointing toward a data-efficient paradigm for chemical synthesis models grounded in published empirical contrasts.

# Results

## Reconstructing contemporary and pre-2026 screening tables

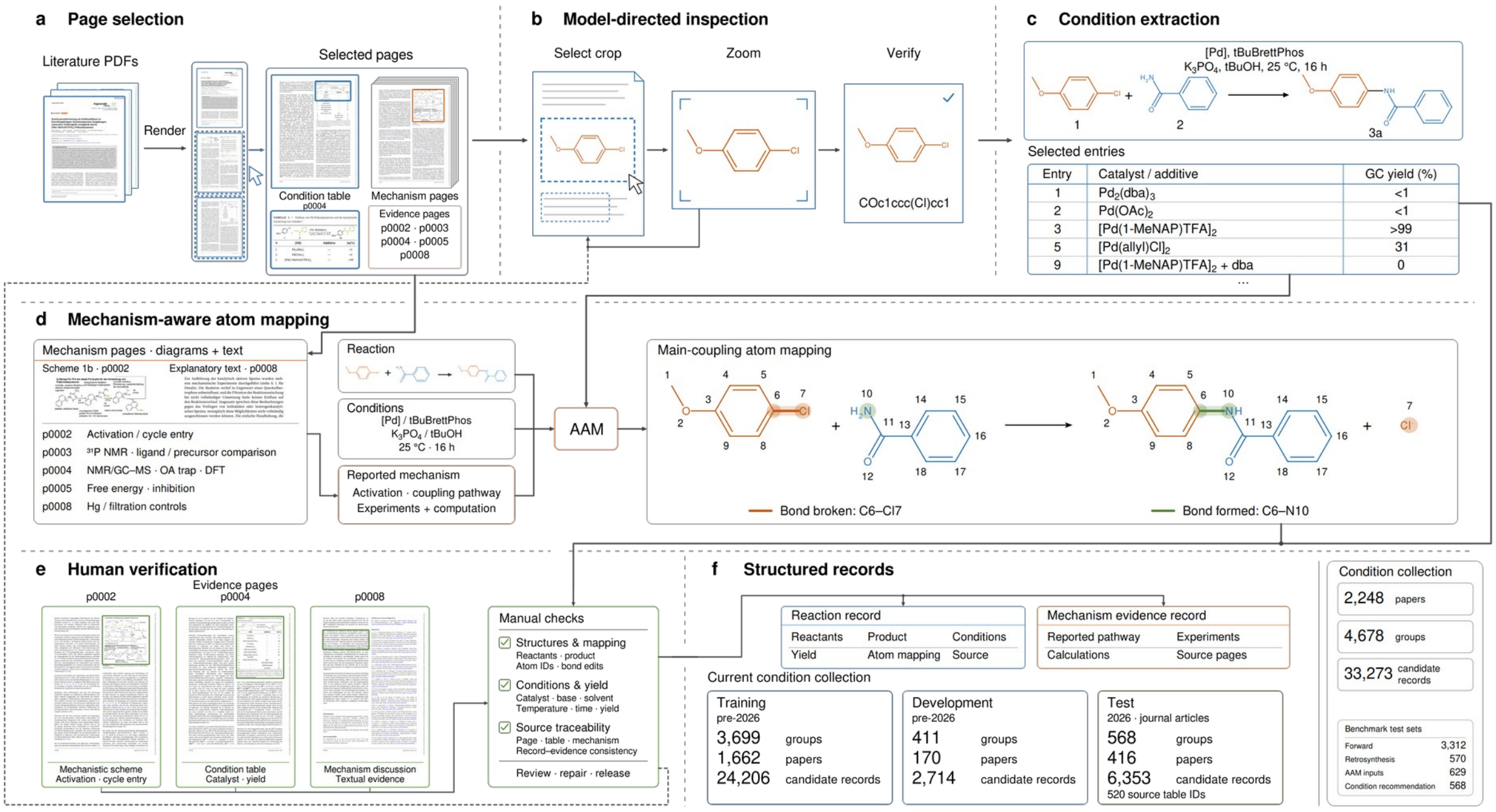

**Figure 2. Reconstructing screening tables and temporal splits across the chemistry literature. a–c**, Reconstructing complete experimental candidates from article pages by merging reaction schemes, baseline procedures, footnotes and row-level edits. **d**, Mechanism-checked atom mapping for the linked structural records. **e**, **f**, Human verification against original articles and dataset partitions separating 568 contemporary (2026) test groups from 3,699 training and 411 development groups across 2,248 papers (Appendix A).

Reconstructing complete candidate records from published screening tables requires merging each row’s parameter changes—such as a catalyst replacement, omitted additive or temperature shift—with the shared reaction scheme, baseline procedure and footnotes. Our extraction workflow locates screening tables across journal pages, associates row-level edits with their shared reaction context, and retains page and table locators for direct human verification against the original article (Fig. 2).

The resulting contemporary (2026) evaluation suite links 568 matched condition-screening groups (drawn from 520 tables in 416 articles, with 4,390 evaluated candidates including 281 zero-yield or failed entries) to companion structural tests covering 3,312 forward-prediction records, 570 retrosynthesis targets and 629 atom-mapping pairs. Unlike our earlier RxnOptBench (552 tables from 232 papers built solely for LLM testing)[23], this corpus ties every screening comparison back to its source reaction and pairs contemporary evaluation with a separate pre-2026 training collection of 3,699 screening groups (1,662 papers) and 411 development groups (170 papers), keeping all 2,248 condition-screening source papers strictly separated across splits.

## Contemporary test reactions go beyond existing benchmarks in all four tasks

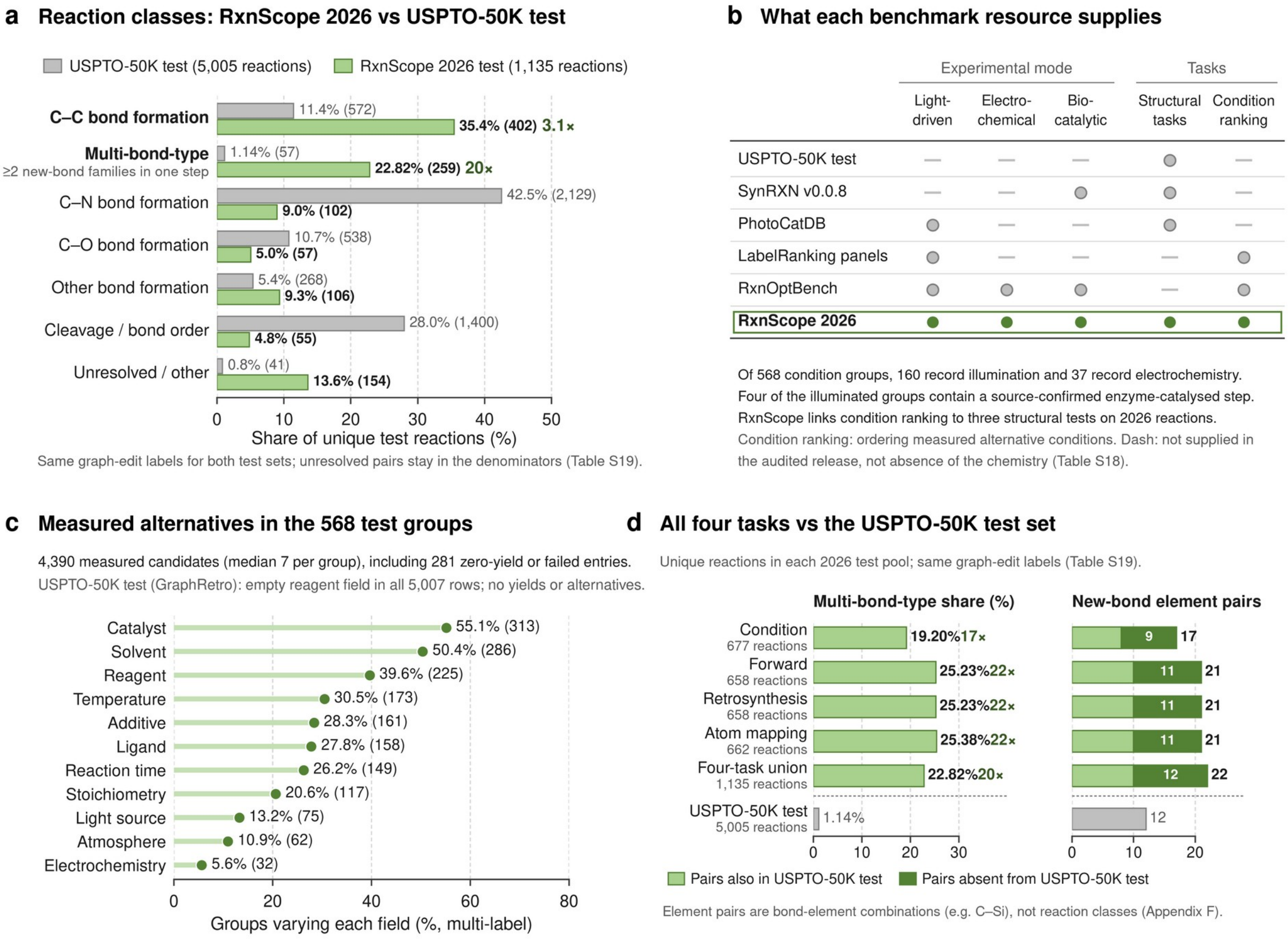

**Figure 3. RxnScope 2026 test set compared with existing benchmarks.** **a**, Reaction classes across unique RxnScope (1,135; four-task union) and USPTO-50K (5,005) test reactions under shared graph-edit labels (multi-bond-type: ≥2 new-bond families in one step; Supplementary Table S19). **b**, Experimental modes and tasks supplied by public reaction resources (dashes denote information not supplied in the audited release; Supplementary Table S18). **c**, Condition fields varied across the 568 condition-test groups (multi-label; 4,390 measured candidates, including 281 zero-yield or failed entries). **d**, Per-task comparison with USPTO-50K on unique 2026 reactions: multi-bond-type share (left) and newly formed bond-element pairs (right; dark segments mark pairs absent from USPTO-50K; bond-element combinations, not reaction classes; Supplementary Table S19 and Appendix F).

The 568 contemporary condition-screening groups (median 7, range 3–38 candidates per reaction) capture the breadth of modern synthetic methodology rather than a narrow set of legacy couplings (Fig. 3a–c and Supplementary Table S20). Among resolved transformations, C–C bond formation (204 groups, 35.9%) and reactions forming multiple bond types in one step (112, 19.7%) predominate, followed by C–N (49, 8.6%), C–O (27, 4.8%) and other bond-forming or bond-cleaving reactions (full counts across all four tasks, including 108 multistep, polymeric or non-molecular unresolved entries, are given in Supplementary Table S20). The test set includes 160 groups with recorded illumination (28.2%), 37 with electrochemical setups (6.5%, including two with illumination) and one with microwave activation. Source articles confirm enzyme-catalysed steps in four of the illuminated groups (0.7% of all 568 groups). The most frequently varied fields are catalysts (55.1%), solvents (50.4%), reagents (39.6%), temperature (30.5%), additives (28.3%) and ligands (27.8%). The companion structural tasks show the same complexity: C–C and multi-bond-type reactions make up 62–70% of forward, retrosynthesis and atom-mapping questions, and across all 1,135 deduplicated test reactions, multi-bond-type transformations occur 20 times as often as in the USPTO-50K test set (22.82% versus 1.14%; Appendix F).

These differences hold for each task separately, not only for the four-task union (Fig. 3d and Supplementary Table S19). Under the same graph-edit labels, reactions forming multiple bond types in one step make up 25.23% of the 658 unique forward-prediction and retrosynthesis reactions (the two tasks share the same reactant–product pairs), 25.38% of the 662 atom-mapping reactions and 19.20% of the 677 condition-test reactions, compared with 1.14% of the 5,005 USPTO-50K test reactions—17 to 22 times as frequent. The newly formed bonds also join a wider range of elements: each structural task contains 21 distinct new-bond element pairs and the condition task 17, against 12 in the USPTO-50K test set, and 12 of the 22 pairs in the four-task union (including C–Si, C–I, C–Cl, O–Si and N–Si) are never formed in that test set (these are bond-element combinations rather than additional reaction classes; Appendix F). For condition recommendation, the difference lies in what is evaluated: the USPTO-50K test release supplies no reagents, yields or alternatives, whereas every RxnScope condition group asks for a ranking of measured alternatives (4,390 candidates, including 281 zero-yield or failed entries), and RxnScope is the only resource in Fig. 3b that combines this ranking task with structural tasks and with light-driven, electrochemical and biocatalytic records.

# Contemporary chemistry separates structural mapping from experimental judgement

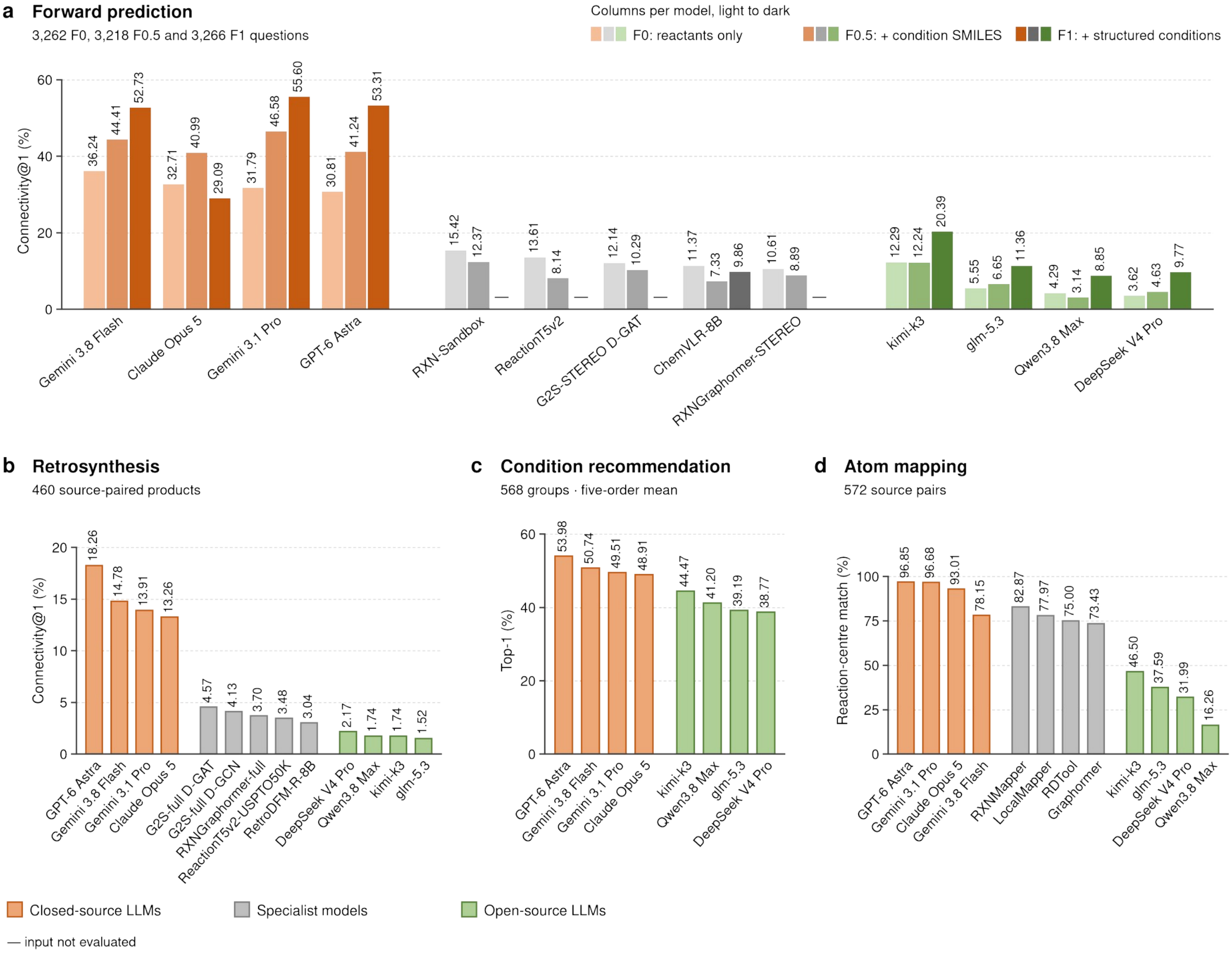

**Figure 4. Four-task evaluation on contemporary (2026) reactions separates atomic mapping from experimental inference.** **a**, Forward top-1 product accuracy (matching molecular connectivity) from reactants alone (F0, 3,262), SMILES conditions (F0.5, 3,218) and text conditions (F1, 3,266). **b**, Retrosynthesis top-1 connectivity accuracy (460 products). **c**, Condition recommendation Top-1 accuracy (568 screening groups, five-order average). **d**, Atom-mapping reaction-centre agreement (572 pairs; unresolved valid outputs count as misses, or 16.43% for Qwen3.8 Max and 97.55% for GPT-6 Astra if counted as matches; Appendix B). Orange, grey and green bars mark closed-source LLMs, specialists and open-source LLMs.

Evaluating frontier LLMs and specialist chemistry models across the four linked tasks shows how reaction conditions govern contemporary outcomes and where current models fall short (Fig. 4). In forward product prediction from reactants alone, top-1 accuracy (matching molecular connectivity) peaks at 36.24% (Gemini 3.8 Flash). For Gemini 3.1 Pro, adding SMILES-encoded reagents raises accuracy from 31.79% to 46.58%, and adding structured text conditions lifts it further to 55.60%. GPT-6 Astra shows a similar rise (30.81% → 41.24% → 53.31%), whereas Claude Opus 5 rises with SMILES conditions (32.71% → 40.99%) before dropping to 29.09% on text conditions (Supplementary Tables S2–S4), and the specialist RXNGraphormer[34] remains near 10% (10.61% with reactants alone and 8.89% with SMILES conditions). Condition information therefore strongly affects predicted outcomes, though models vary in how reliably they use it.

Across tasks, performance splits sharply between structure-constrained correspondence and experimental inference. When both reactants and products are supplied in atom mapping (572 matched reaction pairs), leading LLMs approach ceiling accuracy: GPT-6 Astra achieves 96.85% reaction-centre agreement (96.50% full-mapping equivalence), Gemini 3.1 Pro reaches 96.68% and Claude Opus 5 reaches 93.01%, outpacing the specialist RXNMapper[5] (82.87%). Gemini 3.1 Pro maintains this lead across 4,757 reactions from established external atom-mapping benchmarks (Golden, NatComm and USPTO-3K), including 90.32% versus 72.58% on the complex reaction subset (Appendix E, Supplementary Tables S16 and S17). By contrast, when models must infer chemistry not fixed by the input graphs—proposing precursors in single-step retrosynthesis (at most 18.26% top-1 accuracy for GPT-6 Astra, 14.78% for Gemini 3.8 Flash and 4.57% for G2S D-GAT[35] on 460 matched targets) or selecting the winning experimental condition on the 568 screening tables (at most 53.98% Top-1 for GPT-6 Astra and 79.44% Top-3 for Claude Opus 5)—accuracy drops steeply.

## Empirical contrasts train a contextual condition recommender

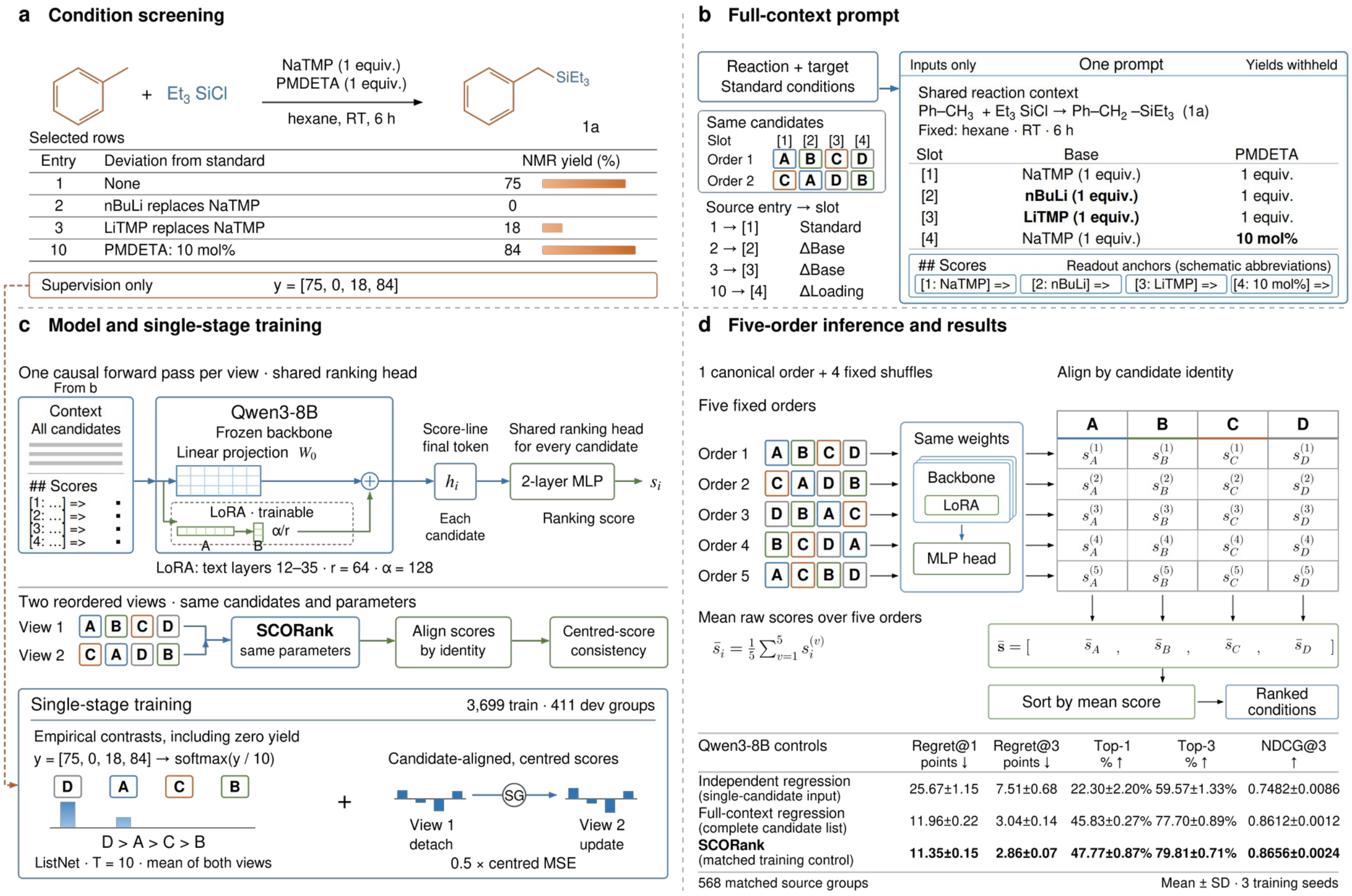

| Entry | Deviation from standard | NMR yield (%) |
| --- | --- | --- |
| 1 | None | 75 |
| 2 | nBuLi replaces NaTMP | 0 |
| 3 | LiTMP replaces NaTMP | 18 |
| 10 | PMDETA: 10 mol% | 84 |

| Slot | Base | PMDETA |
| --- | --- | --- |
| [1] | NaTMP (1 equiv.) | 1 equiv. |
| [2] | **nBuLi (1 equiv.)** | 1 equiv. |
| [3] | **LiTMP (1 equiv.)** | 1 equiv. |
| [4] | NaTMP (1 equiv.) | **10 mol%** |

| A | B | C | D |
| --- | --- | --- | --- |
| $s_A^{(1)}$ | $s_B^{(1)}$ | $s_C^{(1)}$ | $s_D^{(1)}$ |
| $s_A^{(2)}$ | $s_B^{(2)}$ | $s_C^{(2)}$ | $s_D^{(2)}$ |
| $s_A^{(3)}$ | $s_B^{(3)}$ | $s_C^{(3)}$ | $s_D^{(3)}$ |
| $s_A^{(4)}$ | $s_B^{(4)}$ | $s_C^{(4)}$ | $s_D^{(4)}$ |
| $s_A^{(5)}$ | $s_B^{(5)}$ | $s_C^{(5)}$ | $s_D^{(5)}$ |

| Qwen3-8B controls | Regret@1 points ↓ | Regret@3 points ↓ | Top-1 % ↑ | Top-3 % ↑ | NDCG@3 ↑ |
| --- | --- | --- | --- | --- | --- |
| Independent regression (single-candidate input) | 25.67±1.15 | 7.51±0.68 | 22.30±2.20% | 59.57±1.33% | 0.7482±0.0086 |
| Full-context regression (complete candidate list) | 11.96±0.22 | 3.04±0.14 | 45.83±0.27% | 77.70±0.89% | 0.8612±0.0012 |
| **SCORank** (matched training control) | **11.35±0.15** | **2.86±0.07** | **47.77±0.87%** | **79.81±0.71%** | **0.8656±0.0024** |

**Figure 5. How SCORank learns experimental priorities from screening tables.** **a**, **b**, Screening rows supply comparative supervision while outcomes remain withheld from inputs. **c**, LoRA adapts Qwen3-8B and one

shared scoring head scores each candidate after reading the full candidate list; two shuffled orders receive ListNet supervision and an order-consistency penalty (SG, stop-gradient). **d**, Scores are averaged across five candidate orders before sorting. The inset compares three-seed mean ± sample SD on 568 test groups for isolated regression, full-context regression and SCORank under the same training budget (Supplementary Table S14).

For condition recommendation, the same screening tables that evaluate models also supply the comparative supervision needed to train them. Because every row in a screening group shares the target reaction and baseline procedure, outcome differences directly reflect the conditions that changed. SCORank turns these empirical contrasts into a single general-purpose scorer across papers whose reactions, candidate sets and varied parameters differ completely (Fig. 5). In practice, a chemist or upstream proposal tool supplies a target transformation, its shared baseline procedure and any list of candidate variations—whether catalysts, ligands, solvents, additives, temperatures, light sources or electrochemical setups. With yields withheld from the prompt, SCORank reads the reaction together with the full candidate list so that every candidate is scored relative to its competitors, returning a priority ordering that focuses limited bench experiments on the strongest options first.

To realise this open-vocabulary joint scorer across heterogeneous tables, SCORank adapts an open-weight LLM with LoRA and attaches one shared scoring head trained with the ListNet ranking loss[36], allowing successful, low-yield and zero-yield experiments to shape the learned priorities together. To prevent the model from memorising row positions, each screening group is shown in two shuffled orders during training with a penalty encouraging consistent relative scores, and at inference each candidate’s score is averaged over five fixed orders before ranking the candidates.

To separate the effect of joint candidate context from the training objective, we ran a controlled seven-way ablation using the identical Qwen3-8B backbone, 3,699 training groups, three seeds and training budget (Appendix D, Supplementary Tables S14 and S15). Predicting each candidate’s yield in isolation (independent-candidate regression) reaches 22.30% Top-1 accuracy, 59.57% Top-3 accuracy and an average yield shortfall within the top three picks (Regret@3) of 7.51 percentage points. Providing the same yield regressor with the complete list of competing candidates raises performance to 45.83% Top-1, 77.70% Top-3 (+18.13 percentage points, 95% confidence interval [+14.25, +22.22]) and 3.04 Regret@3 (−4.47 points, [−5.56, −3.44]). Replacing regression with ListNet ranking increases mean Top-3 by 1.17 percentage points (interval [−0.84, +3.22], spanning zero), and adding order consistency contributes another +0.94 percentage points ([+0.06, +1.86]), bringing the controlled SCORank run to 47.77% Top-1, 79.81% Top-3 and 2.86 Regret@3. Joint access to competing candidates thus accounts for most of the gain, with listwise ranking and permutation consistency providing smaller refinements.

## Screening supervision outperforms scale and specialist models on modern chemistry

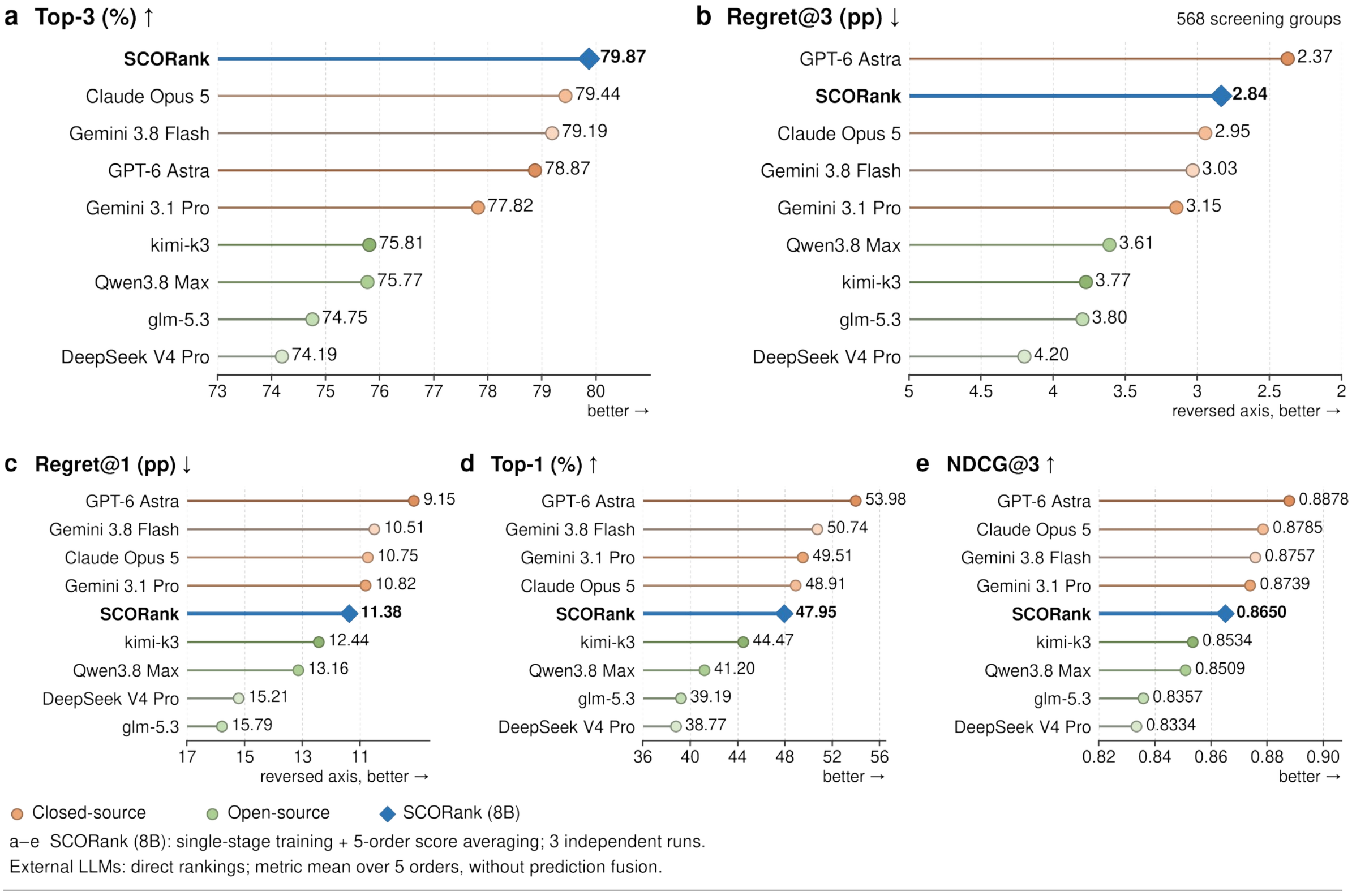

**Figure 6. Condition recommendation on the 568 contemporary (2026) screening groups. a–e**, Top-3 accuracy, Regret@3 (average yield shortfall of the best pick in top 3), Regret@1, Top-1 accuracy and normalized discounted cumulative gain (NDCG@3). Blue diamonds show SCORank (Qwen3-8B, three-seed mean with five-order score averaging); external LLMs show mean performance across five direct rankings (Methods; Supplementary Tables S7 and S11).

Having established joint candidate context as the main driver of performance, we next benchmarked the primary Qwen3-8B SCORank model on the 568 contemporary test tables, where it reaches 47.95 ± 0.81% Top-1 accuracy, 79.87 ± 1.06% Top-3 accuracy and a Regret@3 of 2.84 ± 0.05 percentage points across three independent runs—well ahead of its untuned counterpart (29.93% Top-1, 68.31% Top-3, 4.71 Regret@3; Fig. 6 and Supplementary Tables S8 and S11). In top-three accuracy, this 8-billion-parameter model matches the strongest closed-source LLMs evaluated, closely tracking Claude Opus 5 (79.44% Top-3, 2.95 Regret@3; paired differences +0.43 pp [−2.18, +3.14] and −0.11 [−0.69, +0.47]), whereas GPT-6 Astra achieves 78.87% Top-3 with lower Regret@3 (2.37) and higher Top-1 accuracy (53.98%; Supplementary Table S7). In practical terms, testing only SCORank’s top three recommendations recovers an empirical optimum in nearly four out of five tables while keeping average yield loss below 3 percentage points. Moreover, the primary model trains once in ~3.5 h on a single NVIDIA H200 GPU (39.1 GiB peak memory) and ranks a screening table in ~0.6 s (18.4 GiB), enabling local deployment without sending proprietary chemistry to external servers.

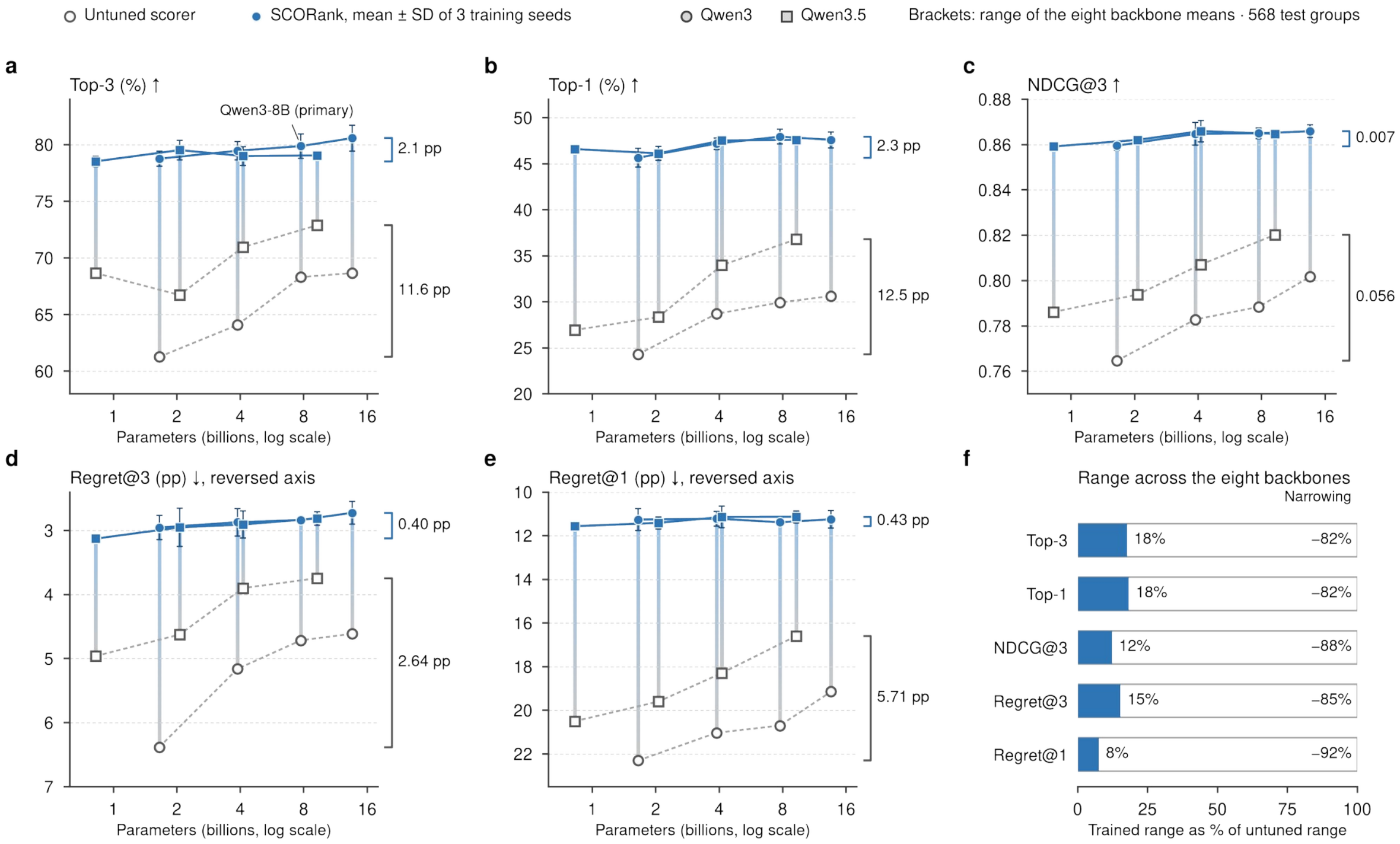

**Figure 7. Screening supervision outweighs model scale across eight open-weight backbones.** **a–e**, Top-3, Top-1, NDCG@3, Regret@3 and Regret@1 on 568 test groups versus backbone size (logarithmic axis). Grey hollow markers show untuned scorers; blue filled markers show SCORank three-seed means (error bars, one sample SD; circles Qwen3, squares Qwen3.5). Regret axes are reversed so higher is better; brackets show inter-backbone spread before and after training. **f**, Post-training spread relative to untuned spread, showing 82–92% convergence across all five metrics (Supplementary Table S9).

Screening supervision also alters the dependence on model scale across eight open-weight backbones spanning 0.8B to 14B parameters (Qwen3-1.7B/4B/8B/14B and Qwen3.5-0.8B/2B/4B/9B), improving all five metrics on every model (Fig. 7 and Supplementary Table S9). Before training, untuned Top-3 spans 11.6 percentage points (61.27% to 72.89%) and does not track size monotonically—the 0.8B model (68.66%) matches the 14B model and exceeds the 8B model (68.31%). After identical training on 3,699 screening tables, all eight models converge within 2.1 percentage points (78.52%–80.58% Top-3), cutting inter-backbone spread by 82–92% across all five metrics (Fig. 7f), with Qwen3.5-0.8B (78.52% Top-3, 3.13 Regret@3) closely approaching the 14B leader (80.58%, 2.72). In this regime, comparative supervision matters more than parameter count.

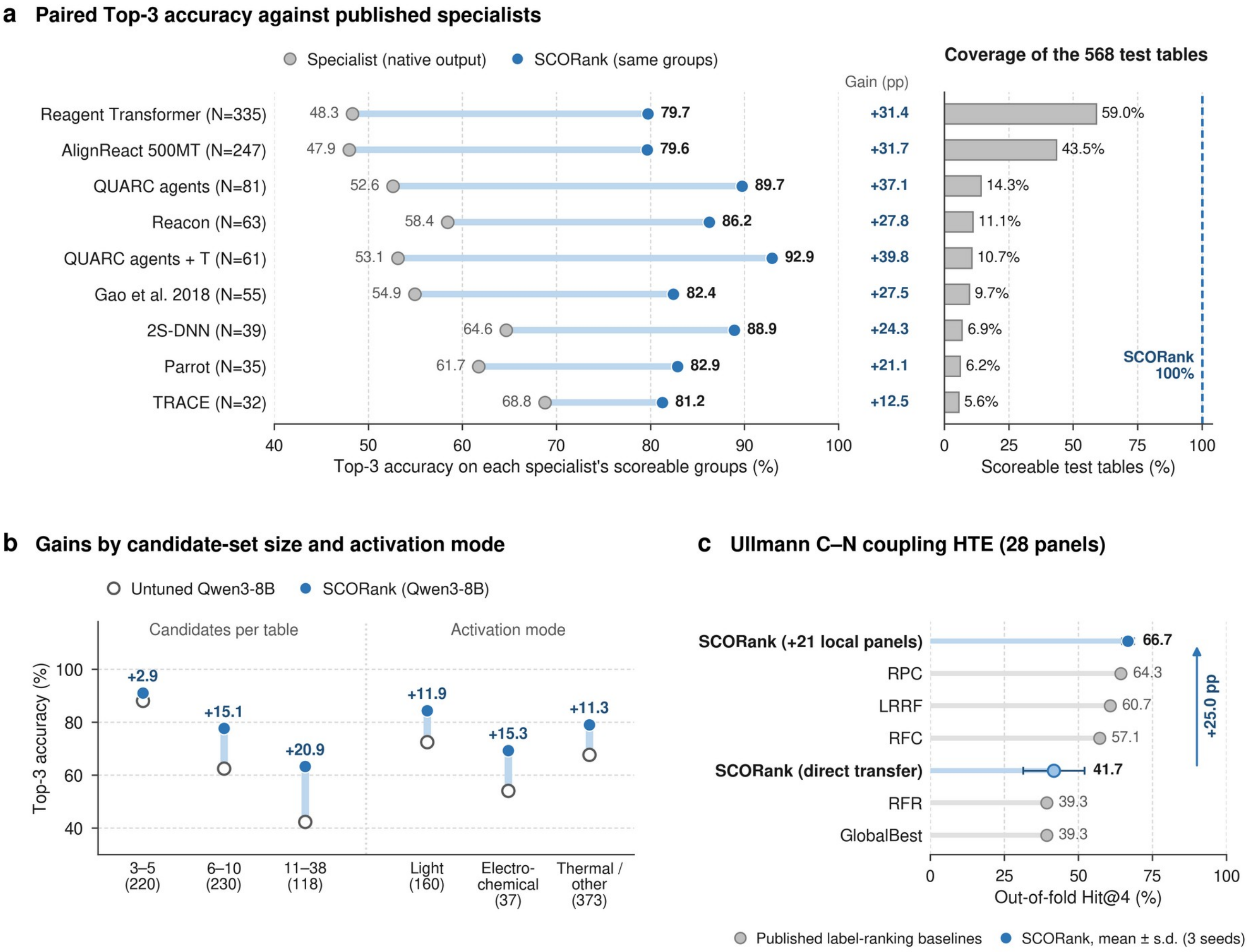

**Figure 8. Specialist model comparison, candidate-set-size scaling and local HTE adaptation.** **a**, Paired Top-3 accuracy (left) and share of the 568 test tables fully scoreable (right) for eight published specialist predictors across nine interfaces versus SCORank (100% coverage; Supplementary Table S10). **b**, SCORank versus untuned Qwen3-8B Top-3 accuracy stratified by candidate-set size and activation mode (Supplementary Table S20). **c**, Out-of-fold Hit@4 on the 28-panel Ullmann C–N coupling HTE benchmark, rising +25.0 pp after 21-panel local adaptation (Supplementary Table S13).

Beyond general-purpose LLMs, SCORank outperforms eight published specialist predictors—Gao’s model, Parrot, Reacon, 2S-DNN, TRACE, AlignReact, Reagent Transformer and QUARC[6,7,10–12,18,37,38]—across nine scoring interfaces in both accuracy and coverage (Fig. 8a and Supplementary Table S10). Relying on fixed reagent vocabularies or restricted templates, these specialists can fully score only 32–335 of the 568 contemporary tables (5.6%–59.0%), whereas SCORank covers all 568 (100%) in one interface. Even on each specialist’s own scoreable subset, SCORank leads every interface by 12.5–39.8 percentage points in Top-3 accuracy while reducing Regret@3 by 1.5–10.6 points (for example, 79.70% versus 48.30% on Reagent Transformer’s 335 groups, and 92.90% versus 53.11% on QUARC’s 61 agent-and-temperature groups).

Stratifying the 568 test groups shows that SCORank’s advantage grows with candidate-set size (Fig. 8b and Supplementary Table S20): over untuned Qwen3-8B, its Top-3 gain widens from +2.9 pp on 3–5 candidates (91.1% versus 88.2%, $N = 220$) to +15.1 pp on 6–10 candidates (77.7% versus 62.6%, $N = 230$) and +20.9 pp on 11–38 candidates (63.3% versus 42.4%, $N = 118$), nearly halving Regret@3 (8.89 to 4.58). In a sensitivity analysis, we excluded 80 groups in which every possible set of three candidates included an optimum. Across the remaining 488 groups, Top-3 accuracy was 76.57% for SCORank and 63.11% for untuned Qwen3-8B, compared with 48.41% expected by chance (Appendix C). Consistent gains hold across light-driven (84.4%, +11.9 pp), electrochemical (69.4%, +15.3 pp) and thermal reactions (79.1%, +11.3 pp), as well as major classes including C–C (77.8%), multi-bond-type (79.8%) and C–N (92.5%) bond formation. Two illustrative 2026 screening tables in Appendix G—a 16-candidate photochemical C–H alkylation and a 14-candidate Cu-catalysed asymmetric C–N bond formation—show how SCORank eliminates zero-yield controls and places 94%-yield optima in its Top-3 even when leading conditions differ by only 1–2% yield.

Finally, evaluating SCORank on combinatorial high-throughput experimentation (HTE) benchmarks[39–42] tests the boundary between chemist-curated screening tables and systematic reagent grids (Fig. 8c). Across 499 adapted HTE panels, zero-shot transfer of literature-trained SCORank does not exceed random ordering (10.42% versus 12.84% Top-3; Appendix C, Supplementary Table S12). However, on the 28-panel Cu-catalysed Ullmann C–N coupling benchmark[41], lightweight adaptation on 21 local panels per fold raises out-of-fold top-four hit rate (Hit@4) from 41.67% to 66.67%—exceeding all five published LabelRanking baselines in Hit@4, though the strongest pairwise label-ranking baseline (Ranking by Pairwise Comparison, RPC) retains higher mean reciprocal rank (MRR, measuring how early the optimum is ranked) and lower Regret@4 (Supplementary Table S13).

## Discussion

Evaluating structural tasks alongside condition screening on contemporary (2026) chemistry clarifies where current models succeed and where they fall short. When reactants and products are both supplied, frontier models now assign atomic correspondence with >96% accuracy; when asked to infer experimental products, precursors or optimal conditions on newly published chemistry, they remain far less reliable (Fig. 4). That contrast reflects a clear chemical distinction: mapping atoms between specified structures is tightly constrained by molecular connectivity, whereas predicting what an experiment will produce or which condition will prevail depends on implicit mechanistic and practical priors beyond the molecular graphs alone. In both forward prediction and condition ranking, experimental context is the main driver of accuracy.

Screening tables make this context directly learnable. Differences in substrates, scales and work-up procedures complicate yield comparisons across papers. Within a screening group, the target reaction and baseline procedure are shared. Even when several conditions change together, SCORank learns to rank the tested combinations from measured outcomes without assigning labels to untested alternatives. In our controlled ablation, SCORank gained 20.24 percentage points in Top-3 accuracy over independent yield regression. Giving the same regressor the full candidate list accounted for 18.13 points of that gain. Screening supervision narrowed the spread in Top-3 accuracy across eight backbones (0.8B–14B) from 11.6 to 2.1 percentage points. Chemists can use SCORank to choose which combinations to test first. With no fixed reagent vocabulary, SCORank can also rerank proposals from template-based, retrieval-based or generative models. Pharmaceutical and process chemists can adapt it in-house while keeping their screening data private. The 8B model trained in 3.5 h on one NVIDIA H200 GPU, and the 0.8B–4B models achieved about 79% Top-3 accuracy.

Literature screens reflect chemists’ judgements about which combinations merit testing, whereas combinatorial HTE grids systematically cross reagents. This difference may explain the uneven zero-shot transfer to HTE (Fig. 8c). On the Ullmann C–N coupling benchmark, adapting SCORank to 21 local panels per fold raised Hit@4 on held-out panels from 41.67% to 66.67%. SCORank ranks only the supplied combinations, and identifying a single optimum remains challenging (mean Top-1 accuracy of 45.7–48.0% across the eight backbones).

Addressing these limits will require progress in both data reporting and synthesis modelling. On the data side, publishing condition-screening tables—including low-yield and failed controls[16]—in machine-readable formats linked to reaction structures would allow comparative supervision to grow with every new methodology paper. On the modelling side, pairing screening-supervised rankers with generative condition proposers, local HTE adaptation or closed-loop Bayesian and bandit optimisation[43–45] offers a practical route toward synthesis planning without fixed reagent vocabularies that balances yield, selectivity and sustainability. Screening tables capture not only what worked, but what was tried and how alternatives compared; making that record learnable brings the comparative logic of bench chemistry[46] directly into synthesis models.

# Methods

## Data sources, reconstruction and partitions

RxnScope test records were reconstructed from 2026 journal article main texts (556 unique papers across the four tasks; 416 papers and 520 screening tables in the 568-group condition test set). For each table, reaction schemes, shared baseline procedures, captions, footnotes and row-level changes were linked and checked via automated structural validation and human verification against the original articles. The separate pre-2026 condition pool comprises 3,699 training groups (1,662 papers, 24,206 candidates) and 411 development groups (170 papers, 2,714 candidates) drawn from 2014–2025 articles and supporting information (full publisher and year breakdowns in Supplementary Table S1). Partitioning kept all 1,803 connected DOI, reaction and product components intact across condition splits, ensuring zero paper or complete-reaction overlap.

## Task inputs and outcome measures

For condition recommendation, models rank supplied candidates against the original reported scalar labels (predominantly yields, with a small fraction of conversion or selectivity values, retained unchanged). Top-1 and Top-3 measure whether the top one or top three recommendations include a highest-outcome candidate; Regret@1 and Regret@3 measure the shortfall from that maximum to the top pick or the best of the top three; and normalized discounted cumulative gain (NDCG@3)[47] evaluates graded ranking quality. In a post hoc sensitivity analysis, we excluded groups in which every possible choice of three candidates included at least one with the highest reported outcome (Appendix C).

For the structural tasks, forward prediction supplies main reactants alone (F0), adds SMILES-representable condition components (F0.5), or adds compact JSON condition text (F1). Predicted products and retrosynthetic precursors are standardised as canonical SMILES and evaluated via strict (stereochemistry-preserving) and connectivity matching as micro-averaged accuracy across the matched test sets (Appendix B). The stereochemistry-aware scorer for RxnScope requires preservation of reactant and product structures, valid atom maps and atom conservation for a reaction-centre match (Appendix B). For the external atom-mapping benchmarks[48–50], we used SynKit 1.5.0 to implement the SynRXN protocol and separately checked mapping validity and structure preservation (Appendix E).

## Full-context scoring and training objective

Each SCORank input places the target reaction, fixed baseline conditions and all candidate blocks before a Scores section containing one scoring line per candidate. The representation at each candidate’s final token is extracted after the last transformer block and RMSNorm, allowing causal self-attention over the entire candidate list. One shared scoring head—LayerNorm, a 512-unit linear layer, GELU, dropout (0.1) and a scalar linear projection—maps candidate representations to ranking scores across all candidates, reactions and permutations. Measured outcomes never enter the input. During training, at most 24 candidates are sampled without replacement from larger groups (sharing the same subset across both shuffled orders); development and test evaluation retain every candidate.

For a screening group with scalar outcomes $y_i$ and predicted scores $s_i$, ListNet defines target probabilities $p_i = \exp(y_i / \tau) / \sum_j \exp(y_j / \tau)$ with temperature $\tau = 10$ (so a 10-point outcome difference equals one target logit) and predicted probabilities $q_i = \exp(s_i) / \sum_j \exp(s_j)$, with cross-entropy loss $-\sum_i p_i \log q_i$. Training averages this listwise loss across two shuffled candidate orders and adds 0.5 times the mean squared difference between scores aligned by candidate identity and centred within each group across the two orders, with stop-gradient applied to the first order so the consistency term updates only the second. LoRA adapters and the shared scoring head are optimised jointly in a single stage.

## Training, checkpoint selection and controlled ablations

Each backbone is trained across three independent random seeds using LoRA rank 64, scaling $\alpha = 128$, dropout 0.05, AdamW (learning rate $4 \times 10^{-5}$, cosine decay, 10% warm-up, weight decay 0.01) and effective batch size 16 screening groups (four epochs, 928 optimiser updates) on a single NVIDIA H200 GPU. Checkpoints are evaluated on the 411 development groups at initialisation and after each epoch, selecting the checkpoint with highest five-order development Top-3 (breaking ties by lower Regret@3 and earlier update) with zero test-set tuning. Untuned scorers use the identical backbone and full-context prompt, computing a zero-shot score from ten fixed rating tokens without training. Published specialist predictors are evaluated via their released ranking heads or conditional-likelihood scoring interfaces on each interface’s fully scoreable subset, bypassing candidate generation (Appendix C).

To disentangle candidate context from loss design, seven controlled Qwen3-8B configurations—independent-candidate yield regression (one candidate per prompt, MSE on outcome/100), full-context yield regression, best-candidate classification, RankNet, pure ListNet, a matched

SCORank reference and a linear-head SCORank variant—were trained on the identical 3,699 training groups, 411 development groups, three seeds and 928-update budget (Appendix D).

## Inference, uncertainty and resource composition

At inference, each SCORank checkpoint scores one canonical candidate order and four fixed shuffles, aligns candidate identities and averages raw scores before sorting; metrics are then averaged across the three independent seeds without cross-seed prediction pooling. External LLMs produce direct rankings for the same five orders under fixed decoding settings, evaluated separately before averaging metrics (full model roster and configurations in Appendix B).

We report sample SD across three training seeds (or five orders for external LLMs) and paired 95% percentile bootstrap confidence intervals from 10,000 resamples clustered by article (416 articles in the primary analysis and 384 in the Top-3 sensitivity analysis), without multiplicity adjustment (Appendix C). Reaction-type composition is evaluated on deduplicated reactant–product pairs across the four test tasks using a shared graph-edit classification also applied to the USPTO-50K test split, retaining unresolved pairs in all totals, with procedure annotations supplying experimental-mode tags (Appendix F).

## Data availability

Structured reaction records, source article locators (DOI, page and table identifiers, without redistributing copyrighted PDFs), benchmark inputs, reference labels and model predictions will be made publicly available on Zenodo upon publication.

## Code availability

Code and configuration files for SCORank training, inference and benchmark evaluation will be made publicly available on Zenodo upon publication.

## Acknowledgements

This work was supported by the National Natural Science Foundation of China (NSFC, grant no. 62474105). We thank Shanghai Artificial Intelligence Laboratory and Shanghai Innovation Institute for their support of this work.

### Author contributions

L.G., F.L. and W.L. constructed the screening-table corpus, developed and trained SCORank, and conducted the benchmark and specialist evaluations. H.W., J.W. and Y.L. conceived and supervised the project. All authors contributed to data interpretation and manuscript writing.

### Competing interests

The authors declare no competing interests.

## References

1. Nobel Prize Outreach. All Nobel Prizes in Chemistry. https://www.nobelprize.org/prizes/lists/all-nobel-prizes-in-chemistry/all/ (2026). Accessed 26 October 2026.
2. Coley, C. W. et al. A graph-convolutional neural network model for the prediction of chemical reactivity. Chem. Sci. 10, 370–377 (2019).
3. Schwaller, P. et al. Molecular transformer: A model for uncertainty-calibrated chemical reaction prediction. ACS Cent. Sci. 5, 1572–1583 (2019).
4. Segler, M. H. S., Preuss, M. & Waller, M. P. Planning chemical syntheses with deep neural networks and symbolic AI. Nature 555, 604–610 (2018).
5. Schwaller, P., Hoover, B., Reymond, J.-L., Strobelt, H. & Laino, T. Extraction of organic chemistry grammar from unsupervised learning of chemical reactions. Sci. Adv. 7, eabe4166 (2021).
6. Gao, H. et al. Using machine learning to predict suitable conditions for organic reactions. ACS Cent. Sci. 4, 1465–1476 (2018).
7. Andronov, M. et al. Reagent prediction with a molecular transformer improves reaction data quality. Chem. Sci. 14, 3235–3246 (2023).
8. Afonina, V. A. et al. Prediction of optimal conditions of hydrogenation reaction using the likelihood ranking approach. Int. J. Mol. Sci. 23, 248 (2022).
9. Maser, M. R. et al. Multilabel classification models for the prediction of cross-coupling reaction conditions. J. Chem. Inf. Model. 61, 156–166 (2021).
10. Wang, X., Hsieh, C.-Y., Yin, X. et al. Generic interpretable reaction condition predictions with open reaction condition datasets and unsupervised learning of reaction center. Research 6, 0231 (2023).
11. Wang, Z., Lin, K., Pei, J. & Lai, L. Reacon: a template- and cluster-based framework for reaction condition prediction. Chem. Sci. 16, 854–866 (2025).
12. Sun, X., Liu, J., Mahjour, B., Jensen, K. F. & Coley, C. W. Data-driven recommendation of agents, temperature, and equivalence ratios for organic synthesis. Chem. Sci. 16, 18176–18189 (2025).
13. Beker, W. et al. Machine learning may sometimes simply capture literature popularity trends: a case study of heterocyclic Suzuki–Miyaura coupling. J. Am. Chem. Soc. 144, 4819–4827 (2022).
14. Li, Z. et al. Manganese-mediated reductive functionalization of activated aliphatic acids and primary amines. Nat. Commun. 11, 5036 (2020).
15. Wang, R.-H. et al. Selective C–C bond cleavage-enabled annulation between β-lactams and π-systems via Ni–Al bimetallic catalysis. Nat. Catal. 9, 645–654 (2026).

16. Gao, W., Raghavan, P., Shprints, R. & Coley, C. W. Revealing the relationship between publication bias and chemical reactivity with contrastive learning. J. Am. Chem. Soc. 147, 8959–8968 (2025).

17. Strieth-Kalthoff, F. et al. Machine learning for chemical reactivity: the importance of failed experiments. Angew. Chem. Int. Ed. 61, e202204647 (2022).

18. Chen, L.-Y. & Li, Y.-P. Enhancing chemical synthesis: a two-stage deep neural network for predicting feasible reaction conditions. J. Cheminform. 16, 11 (2024).

19. Shim, E., Tewari, A., Cernak, T. & Zimmerman, P. M. Recommending reaction conditions with label ranking. Chem. Sci. 16, 4109–4118 (2025).

20. Zhang, Y. et al. Text-augmented multimodal LLMs for chemical reaction condition prediction. arXiv preprint arXiv:2407.15141v2 (2025). URL https://arxiv.org/abs/2407.15141v2. Version 2, revised 25 September 2025.

21. Fan, V. et al. OpenChemIE: an information extraction toolkit for chemistry literature. J. Chem. Inf. Model. 64, 5521–5534 (2024).

22. Leong, S. X., Pablo-García, S., Wong, B. & Aspuru-Guzik, A. MERMaid: Universal multimodal mining of chemical reactions from PDFs using vision-language models. Matter 8, 102331 (2025).

23. Ge, L. et al. RxnOptBench: Benchmarking LLMs for reaction-condition optimization in organic methodology. arXiv preprint arXiv:2610.02242 (2026). URL https://arxiv.org/abs/2610.02242. Accepted to NeurIPS 2026, Evaluations and Datasets Track.

24. Lowe, D. Chemical reactions from US patents (1976–Sep 2016). figshare dataset (2017). URL https://doi.org/10.6084/m9.figshare.5104873.

25. Kearnes, S. M. et al. The Open Reaction Database. J. Am. Chem. Soc. 143, 18820–18826 (2021).

26. Wigh, D. S., Arrowsmith, J., Pomberger, A., Felton, K. C. & Lapkin, A. A. ORDerly: data sets and benchmarks for chemical reaction data. J. Chem. Inf. Model. 64, 3790–3798 (2024).

27. Phan, T.-L., Nguyen Song, N.-N. & Stadler, P. F. SynRXN: An open benchmark and curated dataset for computational reaction modeling. Sci. Data 13, 625 (2026).

28. Xu, J. et al. An artificial intelligence-driven synthesis planning platform (PhotoCat) for photocatalysis. Commun. Chem. 9, 92 (2026).

29. Kovács, D. P., McCorkindale, W. & Lee, A. A. Quantitative interpretation explains machine learning models for chemical reaction prediction and uncovers bias. Nat. Commun. 12, 1695 (2021).

30. Bradshaw, J. et al. Challenging reaction prediction models to generalize to novel chemistry. ACS Cent. Sci. 11, 539–549 (2025).

31. Schneider, N., Stiefl, N. & Landrum, G. A. What’s what: the (nearly) definitive guide to reaction role assignment. J. Chem. Inf. Model. 56, 2336–2346 (2016).

32. Hu, E. J. et al. LoRA: low-rank adaptation of large language models. In International Conference on Learning Representations (2022). URL https://arxiv.org/abs/2106.09685.

33. Yang, A. et al. Qwen3 technical report. arXiv preprint arXiv:2505.09388 (2025). URL https://arxiv.org/abs/2505.09388.

34. Xu, L.-C., Tang, M.-J., An, J., Cao, F. & Qi, Y. A unified pre-trained deep learning framework for cross-task reaction performance prediction and synthesis planning. Nat. Mach. Intell. 7, 1561–1571 (2025).

35. Tu, Z. & Coley, C. W. Permutation invariant graph-to-sequence model for template-free retrosynthesis and reaction prediction. J. Chem. Inf. Model. 62, 3503–3513 (2022).

36. Cao, Z., Qin, T., Liu, T.-Y., Tsai, M.-F. & Li, H. Learning to rank: from pairwise approach to listwise approach. In Proceedings of the 24th International Conference on Machine Learning, 129–136 (2007).

37. Chen, Y. et al. TRACE: Transformation-aware graph refinement for reaction condition prediction. In Proceedings of the AAAI Conference on Artificial Intelligence, vol. 40, 119–127 (2026). URL https://ojs.aaai.org/index.php/AAAI/article/view/36971.

38. Zeng, K. et al. A general-purpose framework for chemical reaction representation with atomic correspondence and flexible condition adaptation. J. Cheminform. 18, 96 (2026).

39. Perera, D. et al. A platform for automated nanomole-scale reaction screening and micromole-scale synthesis in flow. Science 359, 429–434 (2018).

40. Ahneman, D. T., Estrada, J. G., Lin, S., Dreher, S. D. & Doyle, A. G. Predicting reaction performance in C–N cross-coupling using machine learning. Science 360, 186–190 (2018).

41. Samha, M. H. et al. Predicting success in Cu-catalyzed C–N coupling reactions using data science. Sci. Adv. 10, eadn3478 (2024).

42. Stevens, J. M. et al. Advancing base metal catalysis through data science: insight and predictive models for Ni-catalyzed borylation through supervised machine learning. Organometallics 41, 1847–1864 (2022).

43. Shields, B. J. et al. Bayesian reaction optimization as a tool for chemical synthesis. Nature 590, 89–96 (2021).

44. Angello, N. H. et al. Closed-loop optimization of general reaction conditions for heteroaryl Suzuki–Miyaura coupling. Science 378, 399–405 (2022).

45. Wang, J. Y. et al. Identifying general reaction conditions by bandit optimization. Nature 626, 1025–1033 (2024).

46. Graulich, N. & Lieber, L. Why comparing matters – on case comparisons in organic chemistry. Front. Educ. 9, 1374793 (2024).

47. Järvelin, K. & Kekäläinen, J. Cumulated gain-based evaluation of IR techniques. ACM Trans. Inf. Syst. 20, 422–446 (2002).

48. Jaworski, W. et al. Automatic mapping of atoms across both simple and complex chemical reactions. Nat. Commun. 10, 1438 (2019).

49. Lin, A., Dyubankova, N., Madzhidov, T. I. et al. Atom-to-atom mapping: A benchmarking study of popular mapping algorithms and consensus strategies. Mol. Inform. 41, e2100138 (2022).

50. Chen, S., An, S., Babazade, R. & Jung, Y. Precise atom-to-atom mapping for organic reactions via human-in-the-loop machine learning. Nat. Commun. 15, 2250 (2024).

# Supplementary Information: Screening tables as supervision: a contemporary reaction benchmark and data-efficient condition recommendation

Lingli Ge[1,2,3], Fangyuan Li[4,3], Wei Liu[1,3], Pingsen Shi[5], Zi Wang[1], Hao Wei[1,*], Jiang Wu[2,*] & Yuqiang Li[2,*]

[1]National Key Laboratory of Advanced Micro and Nano Manufacture Technology, School of Integrated Circuits, Shanghai Jiao Tong University, Shanghai 200240, China. [2]Shanghai Artificial Intelligence Laboratory, Shanghai, China. [3]Shanghai Innovation Institute, Shanghai, China. [4]Harbin Institute of Technology, Harbin, China. [5]Wuhan University, Wuhan, China. [*]Corresponding authors (in order): Yuqiang Li (liyuqiang@pjlab.org.cn); Jiang Wu (wujiang@pjlab.org.cn); Hao Wei (haowei@sjtu.edu.cn).

November 2026

**Contents:** Appendix A (SCORank methods and corpus provenance, Table S1) · Appendix B (Complete evaluation tables, Tables S2–S6) · Appendix C (Condition-scoring results, paired uncertainty and HTE transfer/adaptation, Tables S7–S13) · Appendix D (Controlled regression and ranking baselines, Tables S14–S15) · Appendix E (Atom mapping on established literature benchmarks, Tables S16–S17) · Appendix F (Resource coverage and reaction-class composition, Tables S18–S20) · Appendix G (Illustrative 2026 screening-table case studies).

# Appendix A: SCORank methods and corpus provenance

## Primary Qwen3-8B: data, architecture and training

The condition-training and development splits contain 3,699 training groups from 1,662 papers and 24,206 measured candidate records, together with 411 development groups from 170 papers and 2,714 candidate records. The training and development splits register 2,456 and 263 screening tables, respectively, which locate the source evidence for reaction-specific groups. The matched condition comparison contains 568 groups from 520 screening tables in 416 papers and 4,390 evaluated candidate records. Each group represents one reaction-specific comparison; a source table can contribute several groups. Training groups with resolved publication years span 2014–2025. Seven additional historical groups are confirmed pre-2026 publications without a resolved exact year. The 2026 RxnScope benchmark was constructed from article main texts; pre-2026 training also reuses historical records and later extractions from supporting information. Explicit supporting-information locators occur in 776 training and 97 development groups; document kind is unspecified for a further 2,415 and 258 historical groups, respectively. Cross-references between evaluated groups and their source records are archived in the reproducibility package.

**Supplementary Table S1. Data provenance by publisher, publication year and document type.** Counts show screening groups (share of split) and unique source papers across training (3,699 / 1,662), development (411 / 170), condition test (568 / 416) and the four-task matched test union (556 papers).

| Publisher | Train (3,699 / 1,662) | Dev (411 / 170) | Cond. Test (568 / 416) | 4-Task Union (556 pap) |
|---|---|---|---|---|
| ACS | 584 (15.8%) / 243 | 100 (24.3%) / 33 | 373 (65.7%) / 271 | 376 (67.6%) |
| Nature Portfolio | 1,806 (48.8%) / 705 | 183 (44.5%) / 67 | 79 (13.9%) / 62 | 88 (15.8%) |
| Wiley | 196 (5.3%) / 81 | 16 (3.9%) / 7 | 107 (18.8%) / 76 | 85 (15.3%) |
| RSC | 952 (25.7%) / 558 | 75 (18.2%) / 49 | 0 / 0 | 0 (0.0%) |
| Elsevier / Cell Press | 93 (2.5%) / 44 | 25 (6.1%) / 10 | 2 (0.4%) / 2 | 2 (0.4%) |
| Beilstein-Institut | 37 (1.0%) / 15 | 7 (1.7%) / 2 | 5 (0.9%) / 3 | 3 (0.5%) |
| AAAS (Science) | 17 (0.5%) / 8 | 2 (0.5%) / 1 | 0 / 0 | 0 (0.0%) |
| BMC / MDPI | 14 (0.4%) / 8 | 3 (0.7%) / 1 | 2 (0.4%) / 2 | 2 (0.4%) |
| Publication years | 2014–2025 (80.2% 2022–25; 7 pre-2026 with year unknown) | 2015–2025 (172 in 2025) | 100% release year 2026 | 100% release year 2026 |
| Document type | Main text + 776 SI + 2,415 historical | Main text + 97 SI + 258 historical | 100% article main text | 100% article main text |

For each reaction, all candidate conditions precede the scoring lines, and measured outcomes are absent from the input. The prompt appends a Scores section after the reaction context, fixed conditions and complete candidate list. Each candidate is followed by a scoring line repeating its varied condition fields, and its representation is read from the final token of that line so causal attention covers every preceding candidate. The candidate representation is read from the last hidden state after the final transformer block and RMSNorm. One shared scoring head applies LayerNorm, a projection to 512 units, GELU, dropout 0.1 and a projection to one scalar score; its weights are shared across all candidates and shuffled orders. The pretrained backbone is frozen except for LoRA adapters with rank 64, $\alpha = 128$ and dropout 0.05. For Qwen3-8B, adapters cover zero-indexed text layers 12–35. The active objective is

$$L = ½ (L_1 + L_2) + 0.5\ \text{MSE}(\text{stopgrad}(c_1), c_2),$$

where $L_1$ and $L_2$ are the ListNet losses for the two candidate orders with target $\text{softmax}(y/10)$. The corresponding score vectors $c_1$ and $c_2$ are centred within each group and aligned by candidate identity. Both orders receive ListNet supervision. The stop-gradient operation on the first vector directs the consistency gradient through the second order only. We optimise the LoRA adapters and shared scoring head jointly.

All three primary Qwen3-8B runs start from pretrained weights with freshly initialised adapters and task heads. Training uses learning rate $4 \times 10^{-5}$, cosine decay, warm-up fraction 0.1, weight decay 0.01, bfloat16, gradient checkpointing, a four-group batch and four accumulation steps. Four epochs correspond to 928 optimiser updates. Training retains at most 24 uniformly sampled candidates per group within 8,192 tokens, with the same sampled candidates in both shuffled orders. Development and test scoring retain the full candidate set within 16,384 tokens. Development evaluation occurs before training and at each epoch end: checkpoints maximise five-order score-averaged Top-3, then minimise Regret@3, then prefer the earlier update. Qwen3-8B selects updates 928, 696 and 696 for seeds 20261013, 20261014 and 20261015, respectively. Adapters and task heads are initialised independently for each run.

Within each checkpoint, raw scores from five fixed candidate orders are aligned by candidate identity and averaged before ranking. Three independently trained checkpoints contribute separate metric estimates, which are summarised by their mean and sample SD. External LLMs supply a direct ranking for each of the five orders; their metrics are averaged after scoring each ranking. The comparison evaluates the complete inference procedure specified for each system.

Each Qwen3-8B run uses one NVIDIA H200. Recorded training-worker time, including development evaluations, averages 3.49 h (range 3.48–3.50 h); five-order inference on the full 785-group condition collection averaged 487.84 s (range 485.02–489.63 s). Peak allocated GPU memory is 39.13 GiB during training and 18.44 GiB during test inference. These timings describe the primary Qwen3-8B configuration rather than the other backbone sizes. They exclude queueing, separate job setup, data preparation, pretraining and the broader experimental search. Active ranking-supervised parameters comprise 116,391,936 LoRA parameters and 2,106,369 shared scoring-head parameters.

We compared Qwen3-1.7B, 4B, 8B and 14B and Qwen3.5-0.8B, 2B, 4B and 9B. All eight backbones used the same data split, training objective, development-set selection rule and three seeds (20261013, 20261014 and 20261015). The archive includes the adapter placement, training settings and selected update for each of these 24 runs (Supplementary Table S9).

## Training set size in an earlier Qwen3-14B experiment

To examine how much supervision is needed for fine-tuning, we reanalysed an earlier Qwen3-14B experiment using nested training sets of 324, 658 and 1,299 screening groups from 209, 418 and 837 papers, respectively. All runs used the same 118 development groups and selected checkpoints by development Top-1 accuracy. Four epochs corresponded to 84, 168 and 328 optimiser updates, respectively. The earlier objective included pairwise ranking and regression terms in addition to listwise ranking and order consistency.

On the 568 matched test groups (4,390 candidates), mean Top-3 accuracy increased from 68.66% for untuned Qwen3-14B to $76.00 \pm 0.41\%$, $78.81 \pm 0.79\%$ and $79.93 \pm 0.00\%$ at the three training sizes (mean ± sample SD across three seeds). At 1,299 groups, each run recovered an optimum in 454 of 568 groups. Training set size and optimiser updates increased together. These results describe the earlier 14B configuration and do not estimate the performance of the primary 8B model at smaller training sizes.

# Appendix B: Complete evaluation tables

Forward F0, F0.5 and F1 retain questions matching one-to-one between releases (excluding split records); retrosynthesis retains targets with unchanged accepted precursor sets. Atom mapping retains 572 of 594 matched pairs (out of 629 curated pairs) after a model-independent check excluded 22 invalid reference pairs. GPT-6 Astra and rows marked Corrected use corrected inputs and references; other general-model and saved specialist scores retain recorded input/reference versions. GPT-6 responses are reused only for identical prompts. All GPT-6 rows use the same matched question subsets as the corresponding recorded-version comparisons. RSGPT forward results assess transfer of the released retrosynthesis checkpoints to product prediction. For each model, the archive links the saved predictions to the inputs and references used for scoring. It includes file checksums, the normalisation and scoring code, and per-question results. The saved predictions retain the information needed for scoring through rank three. Original provider requests are not available for every run.

**Supplementary Table S2. Forward F0 on matched test questions.** Strict preserves reported stereochemistry; Connectivity follows canonical SMILES connectivity matching. Invalid or unsupported predictions remain in the denominator.

| Model | N | Evaluation | Strict@1 | Strict@3 | Conn@1 | Conn@3 |
| --- | --- | --- | --- | --- | --- | --- |
| G2S-STEREO D-GAT | 3262 | Corrected | 8.98 | 10.15 | 12.14 | 13.27 |
| RXNGraphormer-STEREO | 3262 | Corrected | 7.91 | 8.65 | 10.61 | 11.53 |
| BioT5+ | 3262 | Saved | 1.56 | 2.30 | 1.56 | 2.36 |
| ChemLLM-20B-Chat-DPO | 3262 | Saved | 1.50 | 1.78 | 1.50 | 1.78 |
| ChemVLR-8B | 3262 | Corrected | 8.43 | 8.43 | 11.37 | 11.37 |
| Ether0-24B | 3262 | Saved | 4.60 | 5.43 | 5.06 | 6.04 |
| LlaSMol-Mistral-7B | 3262 | Saved | 5.27 | 8.98 | 7.69 | 13.37 |
| nach0-base | 3262 | Saved | 3.03 | 4.08 | 3.10 | 4.69 |
| ReactionT5v2 | 3262 | Corrected | 10.67 | 13.27 | 13.61 | 17.08 |
| RXN-Sandbox | 3262 | Corrected | 11.50 | 17.93 | 15.42 | 21.28 |
| TinyChemVL | 3262 | Saved | 6.44 | 6.44 | 7.42 | 7.42 |
| Qwen3.8 Max | 3262 | Saved | 2.82 | 3.13 | 4.29 | 4.60 |
| GPT-6 Astra | 3262 | Corrected | 20.05 | 21.83 | 30.81 | 35.71 |
| DeepSeek V4 Pro | 3262 | Saved | 2.85 | 5.09 | 3.62 | 6.50 |
| Kimi-K3 | 3262 | Saved | 8.55 | 9.87 | 12.29 | 13.64 |
| Claude Opus 5 | 3262 | Saved | 19.93 | 26.98 | 32.71 | 41.78 |
| Gemini 3.8 Flash | 3262 | Saved | 22.19 | 26.55 | 36.24 | 43.41 |

| Model | N | Evaluation | Strict@1 | Strict@3 | Conn@1 | Conn@3 |
|---|---|---|---|---|---|---|
| Gemini 3.1 Pro | 3262 | Saved | 20.29 | 23.70 | 31.79 | 39.12 |
| GLM-5.3 | 3262 | Saved | 3.71 | 3.77 | 5.55 | 5.76 |
| RSGPT USPTO-50K | 3262 | Saved | 1.62 | 3.65 | 2.48 | 5.58 |
| RSGPT USPTO-FULL | 3262 | Saved | 1.62 | 2.79 | 1.96 | 4.20 |

**Supplementary Table S3. Forward F0.5 on matched test questions.** Strict preserves reported stereochemistry; Connectivity follows canonical SMILES connectivity matching. Invalid or unsupported predictions remain in the denominator.

| Model | N | Evaluation | Strict@1 | Strict@3 | Conn@1 | Conn@3 |
|---|---|---|---|---|---|---|
| G2S-STEREO D-GAT | 3218 | Corrected | 7.68 | 9.85 | 10.29 | 12.21 |
| RXNGraphormer-STEREO | 3218 | Corrected | 6.53 | 7.46 | 8.89 | 9.85 |
| BioT5+ | 3218 | Saved | 4.32 | 5.00 | 4.38 | 5.44 |
| ChemLLM-20B-Chat-DPO | 3218 | Saved | 0.31 | 0.31 | 0.31 | 0.31 |
| ChemVLR-8B | 3218 | Corrected | 5.10 | 5.10 | 7.33 | 7.33 |
| Ether0-24B | 3218 | Saved | 3.45 | 3.95 | 3.95 | 4.54 |
| LlaSMol-Mistral-7B | 3218 | Saved | 3.64 | 5.47 | 5.13 | 7.09 |
| nach0-base | 3218 | Saved | 1.55 | 1.99 | 1.55 | 2.08 |
| ReactionT5v2 | 3218 | Corrected | 6.37 | 8.33 | 8.14 | 10.29 |
| RXN-Sandbox | 3218 | Corrected | 8.48 | 13.89 | 12.37 | 16.59 |
| TinyChemVL | 3218 | Saved | 2.30 | 2.30 | 3.33 | 3.33 |
| Qwen3.8 Max | 3218 | Saved | 2.33 | 2.64 | 3.14 | 3.45 |
| GPT-6 Astra | 3218 | Corrected | 25.92 | 29.27 | 41.24 | 45.56 |
| DeepSeek V4 Pro | 3218 | Saved | 3.98 | 4.79 | 4.63 | 5.69 |
| Kimi-K3 | 3218 | Saved | 7.83 | 10.13 | 12.24 | 14.70 |
| Claude Opus 5 | 3218 | Saved | 26.10 | 37.41 | 40.99 | 48.10 |
| Gemini 3.8 Flash | 3218 | Saved | 26.63 | 36.73 | 44.41 | 50.56 |
| Gemini 3.1 Pro | 3218 | Saved | 26.23 | 33.84 | 46.58 | 51.90 |
| GLM-5.3 | 3218 | Saved | 4.16 | 4.79 | 6.65 | 7.46 |

**Supplementary Table S4. Forward F1 on matched test questions.** Strict preserves reported stereochemistry; Connectivity follows canonical SMILES connectivity matching. Invalid or unsupported predictions remain in the denominator.

| Model | N | Evaluation | Strict@1 | Strict@3 | Conn@1 | Conn@3 |
|---|---|---|---|---|---|---|
| ChemLLM-20B-Chat-DPO | 3266 | Saved | 0.09 | 0.43 | 0.28 | 0.77 |
| ChemVLR-8B | 3266 | Corrected | 7.13 | 7.13 | 9.86 | 9.86 |
| Ether0-24B | 3266 | Saved | 4.81 | 5.76 | 5.39 | 6.37 |
| LlaSMol-Mistral-7B | 3266 | Saved | 2.91 | 5.14 | 3.89 | 6.74 |
| Qwen3.8 Max | 3266 | Saved | 6.43 | 7.90 | 8.85 | 10.90 |

| Model | N | Evaluation | Strict@1 | Strict@3 | Conn@1 | Conn@3 |
| --- | --- | --- | --- | --- | --- | --- |
| GPT-6 Astra | 3266 | Corrected | 35.88 | 41.37 | 53.31 | 57.75 |
| DeepSeek V4 Pro | 3266 | Saved | 6.67 | 9.12 | 9.77 | 12.77 |
| Kimi-K3 | 3266 | Saved | 14.70 | 17.21 | 20.39 | 22.69 |
| Claude Opus 5 | 3266 | Saved | 20.06 | 32.06 | 29.09 | 39.68 |
| Gemini 3.8 Flash | 3266 | Saved | 34.14 | 44.98 | 52.73 | 59.71 |
| Gemini 3.1 Pro | 3266 | Saved | 32.91 | 40.60 | 55.60 | 61.33 |
| GLM-5.3 | 3266 | Saved | 7.53 | 8.30 | 11.36 | 12.77 |

**Supplementary Table S5. Retrosynthesis on matched test questions.** Strict preserves reported stereochemistry; Connectivity follows canonical SMILES connectivity matching. Invalid or unsupported predictions remain in the denominator.

| Model | N | Evaluation | Strict@1 | Strict@3 | Conn@1 | Conn@3 |
| --- | --- | --- | --- | --- | --- | --- |
| G2S-full D-GAT | 460 | Corrected | 3.91 | 6.74 | 4.57 | 7.39 |
| G2S-full D-GCN | 460 | Corrected | 3.70 | 5.22 | 4.13 | 5.87 |
| RXNGraphormer-full | 460 | Corrected | 2.83 | 3.70 | 3.70 | 4.57 |
| BioT5+ | 460 | Saved | 1.09 | 1.09 | 1.09 | 1.09 |
| nach0-base | 460 | Saved | 1.30 | 1.30 | 1.52 | 1.52 |
| C3LM | 460 | Saved | 1.74 | 2.83 | 2.17 | 3.26 |
| Ether0-24B | 460 | Saved | 0.65 | 0.87 | 0.65 | 0.87 |
| LlaSMol-Mistral-7B | 460 | Saved | 1.52 | 3.48 | 1.74 | 3.91 |
| LoGOS-8B | 460 | Saved | 1.30 | 1.52 | 1.52 | 1.74 |
| RetroDFM-R-8B | 460 | Corrected | 2.83 | 3.26 | 3.04 | 3.48 |
| ReactionT5v2-USPTO50K | 460 | Corrected | 3.04 | 5.65 | 3.48 | 6.09 |
| RXN-Sandbox | 460 | Saved | 0.65 | 1.30 | 0.65 | 1.30 |
| 3D-MolT5 official | 460 | Saved | 1.30 | 1.30 | 1.30 | 1.30 |
| Qwen3.8 Max | 460 | Saved | 1.74 | 2.39 | 1.74 | 2.39 |
| DeepSeek V4 Pro | 460 | Saved | 2.17 | 2.61 | 2.17 | 2.61 |
| Kimi-K3 | 460 | Saved | 1.74 | 3.26 | 1.74 | 3.48 |
| Claude Opus 5 | 460 | Saved | 12.39 | 16.96 | 13.26 | 18.48 |
| GPT-6 Astra | 460 | Corrected | 15.87 | 19.78 | 18.26 | 22.61 |
| Gemini 3.8 Flash | 460 | Saved | 14.13 | 18.26 | 14.78 | 19.57 |
| Gemini 3.1 Pro | 460 | Saved | 12.17 | 16.74 | 13.91 | 19.13 |
| GLM-5.3 | 460 | Saved | 1.52 | 2.17 | 1.52 | 2.17 |
| RSGPT USPTO-50K | 460 | Saved | 1.52 | 3.04 | 1.52 | 3.26 |
| RSGPT USPTO-FULL | 460 | Saved | 0.87 | 3.04 | 0.87 | 3.26 |

**Supplementary Table S6. Atom mapping evaluated with the same stereochemistry-aware scorer on 572 reaction pairs.** Predictions must preserve reactant and product structures, produce valid atom maps and conserve atoms before matching against any accepted reference mapping. Ranges bound the centre scores for unresolved valid outputs: one Qwen3.8 Max output and four GPT-6 Astra outputs. The GPT-6 interval is 554–558 hits out of 572; its full-mapping equivalence has 552 hits. The centre and full-correspondence metrics are distinct.

| Model | Evaluation | Centre (%) | MapEq (%) |
| --- | --- | --- | --- |
| RXNMapper | Corrected | 82.87 | 81.64 |
| LocalMapper | Corrected | 77.97 | 77.45 |
| Graphormer | Corrected | 73.43 | 72.03 |
| RDTool | Corrected | 75.00 | 74.13 |
| DeepSeek V4 Pro | Saved | 31.99 | 31.99 |
| Qwen3.8 Max | Saved | 16.26–16.43 | 16.26 |
| Gemini 3.8 Flash | Saved | 78.15 | 77.80 |
| Gemini 3.1 Pro | Saved | 96.68 | 96.33 |
| GPT-6 Astra | Corrected | 96.85–97.55 | 96.50 |
| Claude Opus 5 | Saved | 93.01 | 92.83 |
| Kimi-K3 | Saved | 46.50 | 46.50 |
| GLM-5.3 | Saved | 37.59 | 37.24 |

# Appendix C: Condition-scoring results and paired uncertainty

Evaluated subsets are fixed by matched question IDs. We selected the primary checkpoints using development data alone. Each specialist uses its published scoring interface and missing-score rules. Article-clustered paired intervals compare only systems scored on identical candidate and label versions; GPT-6 Astra is reported on the corrected candidate version.

**Supplementary Table S7. Condition recommendation on the 568 matched screening groups.** SCORank SD is across three training seeds; external SD is across five separately evaluated candidate orders. Hit rates are percent, regrets are reported outcome points and NDCG is dimensionless. GPT-6 Astra is scored on 5,401 numerical-outcome candidates and other systems on 4,390 evaluated candidates across the same 568 screening groups. Paired inference uses systems sharing the same candidate and label versions.

| Method | Top-1 | Top-3 | Regret@1 | Regret@3 | NDCG@3 |
| --- | --- | --- | --- | --- | --- |
| SCORank (Qwen3-8B) | 47.95±0.81 | 79.87±1.06 | 11.38±0.12 | 2.84±0.05 | 0.8650±0.0024 |
| Claude Opus 5 | 48.91±1.08 | 79.44±1.16 | 10.75±0.20 | 2.95±0.27 | 0.8785±0.0040 |
| Gemini 3.8 Flash | 50.74±1.15 | 79.19±0.84 | 10.51±0.16 | 3.03±0.20 | 0.8757±0.0014 |
| Gemini 3.1 Pro | 49.51±1.15 | 77.82±0.92 | 10.82±0.26 | 3.15±0.15 | 0.8739±0.0022 |
| Kimi-K3 | 44.47±0.91 | 75.81±0.73 | 12.44±0.16 | 3.77±0.13 | 0.8534±0.0015 |
| Qwen3.8 Max | 41.20±1.49 | 75.77±0.84 | 13.16±0.42 | 3.61±0.13 | 0.8509±0.0014 |
| GPT-6 Astra | 53.98±1.57 | 78.87±0.76 | 9.15±0.30 | 2.37±0.13 | 0.8878±0.0019 |
| GLM-5.3 | 39.19±2.34 | 74.75±0.94 | 15.79±0.54 | 3.80±0.29 | 0.8357±0.0048 |
| DeepSeek V4 Pro | 38.77±0.83 | 74.19±1.10 | 15.21±0.66 | 4.20±0.26 | 0.8334±0.0069 |

**Supplementary Table S8. Primary Qwen3-8B metrics by independent training seed.** Five candidate orders are score-averaged within each checkpoint; no cross-seed predictions are combined.

| Seed | Top-1 | Top-3 | Regret@1 | Regret@3 | NDCG@3 |
| --- | --- | --- | --- | --- | --- |
| 20261013 | 48.42 | 80.99 | 11.39 | 2.85 | 0.8674 |
| 20261014 | 47.01 | 78.87 | 11.50 | 2.88 | 0.8650 |
| 20261015 | 48.42 | 79.75 | 11.26 | 2.78 | 0.8627 |

**Supplementary Table S9. Eight complete backbone families on the same 568 groups.** Each trained entry averages all three development-selected seeds; untuned controls retain the same candidate information and score-averaging protocol.

| Backbone / method | Top-1 | Top-3 | Regret@1 | Regret@3 | NDCG@3 |
| --- | --- | --- | --- | --- | --- |
| Qwen3-1.7B / untuned | 24.30 | 61.27 | 22.31 | 6.38 | 0.7647 |
| Qwen3-1.7B / SCORank | 45.66±1.00 | 78.76±0.67 | 11.26±0.50 | 2.95±0.19 | 0.8595±0.0020 |
| Qwen3-4B / untuned | 28.70 | 64.08 | 21.03 | 5.16 | 0.7828 |
| Qwen3-4B / SCORank | 47.18±0.63 | 79.46±0.81 | 11.22±0.33 | 2.87±0.22 | 0.8647±0.0050 |

| Backbone / method | Top-1 | Top-3 | Regret@1 | Regret@3 | NDCG@3 |
| --- | --- | --- | --- | --- | --- |
| Qwen3-8B / untuned | 29.93 | 68.31 | 20.70 | 4.71 | 0.7884 |
| Qwen3-8B / SCORank | 47.95±0.81 | 79.87±1.06 | 11.38±0.12 | 2.84±0.05 | 0.8650±0.0024 |
| Qwen3-14B / untuned | 30.63 | 68.66 | 19.15 | 4.61 | 0.8017 |
| Qwen3-14B / SCORank | 47.59±0.87 | 80.58±1.15 | 11.25±0.40 | 2.72±0.18 | 0.8659±0.0028 |
| Qwen3.5-0.8B / untuned | 26.94 | 68.66 | 20.50 | 4.96 | 0.7861 |
| Qwen3.5-0.8B / SCORank | 46.60±0.37 | 78.52±0.47 | 11.56±0.19 | 3.13±0.07 | 0.8592±0.0018 |
| Qwen3.5-2B / untuned | 28.35 | 66.73 | 19.60 | 4.62 | 0.7938 |
| Qwen3.5-2B / SCORank | 46.13±0.77 | 79.52±0.87 | 11.41±0.27 | 2.95±0.30 | 0.8621±0.0017 |
| Qwen3.5-4B / untuned | 33.98 | 70.95 | 18.29 | 3.90 | 0.8071 |
| Qwen3.5-4B / SCORank | 47.54±0.47 | 78.99±0.81 | 11.14±0.50 | 2.91±0.21 | 0.8660±0.0047 |
| Qwen3.5-9B / untuned | 36.80 | 72.89 | 16.60 | 3.74 | 0.8202 |
| Qwen3.5-9B / SCORank | 47.59±0.10 | 79.05±0.30 | 11.13±0.28 | 2.81±0.11 | 0.8647±0.0005 |

**Supplementary Table S10. Nine published specialist condition-scoring interfaces compared with SCORank on each interface’s fully scoreable screening groups (all supplied candidates included).**

| Interface / method | N | Top-1 | Top-3 | Regret@1 | Regret@3 | NDCG@3 |
| --- | --- | --- | --- | --- | --- | --- |
| Gao et al. (2018) / native | 55 | 21.09 | 54.91 | 29.63 | 9.47 | 0.7070 |
| Gao et al. (2018) / SCORank | 55 | 38.79 | 82.42 | 10.67 | 1.73 | 0.8713 |
| Parrot / native | 35 | 18.29 | 61.71 | 29.82 | 7.57 | 0.7532 |
| Parrot / SCORank | 35 | 36.19 | 82.86 | 11.95 | 2.36 | 0.8671 |
| Reacon / native | 63 | 19.37 | 58.41 | 27.50 | 8.20 | 0.7063 |
| Reacon / SCORank | 63 | 43.92 | 86.24 | 9.75 | 1.48 | 0.8752 |
| 2S-DNN / native | 39 | 18.97 | 64.62 | 24.63 | 4.42 | 0.7845 |
| 2S-DNN / SCORank | 39 | 44.44 | 88.89 | 8.50 | 1.24 | 0.9239 |
| TRACE / native | 32 | 28.12 | 68.75 | 18.49 | 4.11 | 0.8264 |
| TRACE / SCORank | 32 | 39.58 | 81.25 | 9.07 | 2.58 | 0.8736 |
| AlignReact 500MT / native | 247 | 14.17 | 47.94 | 33.78 | 11.29 | 0.6703 |
| AlignReact 500MT / SCORank | 247 | 45.88 | 79.62 | 11.12 | 2.84 | 0.8662 |
| Reagent Transformer / native | 335 | 14.57 | 48.30 | 32.71 | 12.35 | 0.6683 |
| Reagent Transformer / SCORank | 335 | 44.28 | 79.70 | 11.58 | 2.90 | 0.8655 |
| QUARC agents / native | 81 | 15.06 | 52.59 | 30.34 | 9.64 | 0.7088 |
| QUARC agents / SCORank | 81 | 46.09 | 89.71 | 9.48 | 0.86 | 0.8961 |
| QUARC agents + T / native | 61 | 17.70 | 53.11 | 27.06 | 11.10 | 0.7061 |
| QUARC agents + T / SCORank | 61 | 50.27 | 92.90 | 8.18 | 0.52 | 0.8998 |

**Supplementary Table S11. Paired differences: trained minus comparator.** Percentile 95% intervals use 10,000 article-clustered bootstrap resamples over 416 papers. Metrics are averaged over fixed seeds/orders before paired resampling. Exploratory intervals condition on the recorded predictions and use no multiplicity adjustment.

| Comparison | Metric | Difference | 95% CI |
| --- | --- | --- | --- |
| SCORank (Qwen3-1.7B) / Untuned (Qwen3-1.7B) | Top-1 | +21.36 | [+16.78, +26.05] |
| SCORank (Qwen3-1.7B) / Untuned (Qwen3-1.7B) | Top-3 | +17.49 | [+13.39, +21.78] |
| SCORank (Qwen3-1.7B) / Untuned (Qwen3-1.7B) | Regret@1 | −11.04 | [−13.37, −8.83] |
| SCORank (Qwen3-1.7B) / Untuned (Qwen3-1.7B) | Regret@3 | −3.43 | [−4.58, −2.35] |
| SCORank (Qwen3-1.7B) / Untuned (Qwen3-1.7B) | NDCG@3 | +0.0948 | [+0.0779, +0.1131] |
| SCORank (Qwen3-4B) / Untuned (Qwen3-4B) | Top-1 | +18.49 | [+13.96, +23.03] |
| SCORank (Qwen3-4B) / Untuned (Qwen3-4B) | Top-3 | +15.38 | [+11.23, +19.57] |
| SCORank (Qwen3-4B) / Untuned (Qwen3-4B) | Regret@1 | −9.81 | [−12.09, −7.65] |
| SCORank (Qwen3-4B) / Untuned (Qwen3-4B) | Regret@3 | −2.29 | [−3.36, −1.29] |
| SCORank (Qwen3-4B) / Untuned (Qwen3-4B) | NDCG@3 | +0.0819 | [+0.0661, +0.0985] |
| SCORank (Qwen3-8B) / Untuned (Qwen3-8B) | Top-1 | +18.02 | [+13.77, +22.48] |
| SCORank (Qwen3-8B) / Untuned (Qwen3-8B) | Top-3 | +11.56 | [+7.91, +15.37] |
| SCORank (Qwen3-8B) / Untuned (Qwen3-8B) | Regret@1 | −9.32 | [−11.38, −7.46] |
| SCORank (Qwen3-8B) / Untuned (Qwen3-8B) | Regret@3 | −1.88 | [−2.82, −0.99] |
| SCORank (Qwen3-8B) / Untuned (Qwen3-8B) | NDCG@3 | +0.0766 | [+0.0619, +0.0921] |
| SCORank (Qwen3-14B) / Untuned (Qwen3-14B) | Top-1 | +16.96 | [+12.79, +21.28] |
| SCORank (Qwen3-14B) / Untuned (Qwen3-14B) | Top-3 | +11.91 | [+8.16, +15.80] |
| SCORank (Qwen3-14B) / Untuned (Qwen3-14B) | Regret@1 | −7.90 | [−9.93, −6.03] |

| Comparison | Metric | Difference | 95% CI |
| --- | --- | --- | --- |
| SCORank (Qwen3-14B) / Untuned (Qwen3-14B) | Regret@3 | −1.89 | [−2.80, −1.03] |
| SCORank (Qwen3-14B) / Untuned (Qwen3-14B) | NDCG@3 | +0.0642 | [+0.0499, +0.0796] |
| SCORank (Qwen3.5-0.8B) / Untuned (Qwen3.5-0.8B) | Top-1 | +19.66 | [+15.29, +24.13] |
| SCORank (Qwen3.5-0.8B) / Untuned (Qwen3.5-0.8B) | Top-3 | +9.86 | [+5.92, +13.90] |
| SCORank (Qwen3.5-0.8B) / Untuned (Qwen3.5-0.8B) | Regret@1 | −8.94 | [−11.34, −6.66] |
| SCORank (Qwen3.5-0.8B) / Untuned (Qwen3.5-0.8B) | Regret@3 | −1.83 | [−2.88, −0.82] |
| SCORank (Qwen3.5-0.8B) / Untuned (Qwen3.5-0.8B) | NDCG@3 | +0.0730 | [+0.0574, +0.0896] |
| SCORank (Qwen3.5-2B) / Untuned (Qwen3.5-2B) | Top-1 | +17.78 | [+13.54, +21.97] |
| SCORank (Qwen3.5-2B) / Untuned (Qwen3.5-2B) | Top-3 | +12.79 | [+8.99, +16.81] |
| SCORank (Qwen3.5-2B) / Untuned (Qwen3.5-2B) | Regret@1 | −8.19 | [−10.04, −6.39] |
| SCORank (Qwen3.5-2B) / Untuned (Qwen3.5-2B) | Regret@3 | −1.67 | [−2.70, −0.69] |
| SCORank (Qwen3.5-2B) / Untuned (Qwen3.5-2B) | NDCG@3 | +0.0683 | [+0.0535, +0.0833] |
| SCORank (Qwen3.5-4B) / Untuned (Qwen3.5-4B) | Top-1 | +13.56 | [+9.14, +17.89] |
| SCORank (Qwen3.5-4B) / Untuned (Qwen3.5-4B) | Top-3 | +8.04 | [+4.50, +11.54] |
| SCORank (Qwen3.5-4B) / Untuned (Qwen3.5-4B) | Regret@1 | −7.15 | [−9.20, −5.18] |
| SCORank (Qwen3.5-4B) / Untuned (Qwen3.5-4B) | Regret@3 | −0.99 | [−1.81, −0.19] |
| SCORank (Qwen3.5-4B) / Untuned (Qwen3.5-4B) | NDCG@3 | +0.0589 | [+0.0445, +0.0736] |
| SCORank (Qwen3.5-9B) / Untuned (Qwen3.5-9B) | Top-1 | +10.80 | [+6.85, +14.76] |
| SCORank (Qwen3.5-9B) / Untuned (Qwen3.5-9B) | Top-3 | +6.16 | [+2.83, +9.54] |
| SCORank (Qwen3.5-9B) / Untuned (Qwen3.5-9B) | Regret@1 | −5.47 | [−7.23, −3.75] |

| Comparison | Metric | Difference | 95% CI |
| --- | --- | --- | --- |
| SCORank (Qwen3.5-9B) / Untuned (Qwen3.5-9B) | Regret@3 | −0.93 | [−1.70, −0.21] |
| SCORank (Qwen3.5-9B) / Untuned (Qwen3.5-9B) | NDCG@3 | +0.0445 | [+0.0325, +0.0571] |
| SCORank (Qwen3-8B) / Claude Opus 5 | Top-3 | +0.43 | [−2.18, +3.14] |
| SCORank (Qwen3-8B) / Claude Opus 5 | Regret@3 | −0.11 | [−0.69, +0.47] |

## Sensitivity of Top-3 accuracy to candidate-set size and ties

For the Qwen3-8B comparison, we calculated the exact probability that three candidates drawn uniformly without replacement included at least one candidate with the highest reported outcome. Within each group, we divided the number of such triples by the total number of possible triples. Averaging these probabilities over all 568 groups (4,390 candidates) gave a random Top-3 hit rate of 55.68%. The corresponding rates were 81.93%, 44.40% and 28.70% for groups of 3–5, 6–10 and 11–38 candidates, respectively, for the size strata defined in Supplementary Table S20.

Every possible triple included a candidate with the highest observed outcome in 80 groups. Of these, 69 contained exactly three candidates. In the other 11 groups, ties for the highest outcome left fewer than three candidates below that maximum. Excluding these groups left 488 groups from 384 articles. Top-3 accuracy was 76.57% for SCORank, 63.11% for untuned Qwen3-8B and 48.41% in expectation under random selection. The paired gain over the untuned model was 13.46 percentage points (95% confidence interval 9.22–17.85, based on 10,000 article-clustered bootstrap resamples). The primary analysis retains all 568 groups.

## External transfer to high-throughput experimentation panels

The external transfer set contains 499 candidate panels, 11,731 measured candidates and 91 reaction clusters, adapted from public high-throughput screens of Suzuki–Miyaura coupling [39], Buchwald–Hartwig amination [40], Cu-catalysed Ullmann-type C–N coupling [41] and Ni-catalysed aryl borylation [42]. Large screens are partitioned by fixed input-only rules into panels of at most 24 candidates. This evaluates candidate ranking within the adapted panels; reaction clusters provide the grouping unit. The panels pass the recorded overlap checks against the actual training and development inputs. Three training product graphs remain unresolved, for which source-product guards and all known reactants were checked; foundation-model pretraining is outside the scope of this overlap assessment.

Across these panels, direct transfer of the primary checkpoints gives Top-3 of 10.42% and Regret@3 of 20.49, compared with analytic random-ranking expectations of 12.84% and 18.45. Results vary by source: the primary checkpoints exceed random Top-3 on Suzuki–Miyaura and Ullmann panels, while the Buchwald–Hartwig and aryl-borylation panels show the reverse ordering. These outcomes distinguish transfer to adapted high-throughput screens from performance on the matched literature screening groups. Two earlier checkpoint families trained on smaller literature collections (1,299 and 1,904 groups) are listed for reference. Suzuki–Miyaura outcomes are UV peak-area percentages; regret retains each source’s reported outcome scale.

**Supplementary Table S12. Direct transfer to adapted public experimental panels.** Trained values are means ± sample SD over three literature-training seeds, without task-specific adaptation; random values are exact expectations for the same candidate sets. Panel counts and reaction clusters are both shown to distinguish input partitions from independent reactions. Top-3 is percent, Regret@3 is in the reported outcome scale and NDCG is dimensionless. The first four rows report all sources; source-specific rows compare the primary checkpoints with random ranking. The two borylation subsets (EtOH and MeOH) share the same 33 substrate reaction clusters, yielding 91 unique clusters overall (15 + 15 + 33 + 28).

| Source / checkpoint | Panels | Clusters | Top-3 | Regret@3 | NDCG@3 |
| --- | --- | --- | --- | --- | --- |
| All sources / SCORank 8B (3,699 groups) | 499 | 91 | 10.42±1.25 | 20.49±0.61 | 0.5016±0.0030 |
| All sources / Earlier 14B (1,299 groups) | 499 | 91 | 10.89±0.70 | 20.11±0.40 | 0.5069±0.0022 |
| All sources / Earlier 8B (1,904 groups) | 499 | 91 | 12.22±1.25 | 20.10±1.28 | 0.5119±0.0130 |
| All sources / Random expectation | 499 | 91 | 12.84 | 18.45 | 0.5193 |
| Buchwald–Hartwig / SCORank 8B (3,699 groups) | 165 | 15 | 6.06±1.21 | 18.68±1.53 | 0.4493±0.0236 |
| Buchwald–Hartwig / Random expectation | 165 | 15 | 12.52 | 15.59 | 0.5003 |
| Suzuki–Miyaura / SCORank 8B (3,699 groups) | 240 | 15 | 13.06±1.46 | 21.81±0.84 | 0.5491±0.0092 |
| Suzuki–Miyaura / Random expectation | 240 | 15 | 12.50 | 21.91 | 0.5224 |
| Borylation (EtOH) / SCORank 8B (3,699 groups) | 33 | 33 | 5.05±1.75 | 21.57±6.34 | 0.4186±0.0272 |
| Borylation (EtOH) / Random expectation | 33 | 33 | 13.10 | 14.57 | 0.5885 |
| Borylation (MeOH) / SCORank 8B (3,699 groups) | 33 | 33 | 5.05±1.75 | 26.73±3.62 | 0.4374±0.0160 |
| Borylation (MeOH) / Random expectation | 33 | 33 | 13.47 | 16.40 | 0.5874 |

| Source / checkpoint | Panels | Clusters | Top-3 | Regret@3 | NDCG@3 |
| --- | --- | --- | --- | --- | --- |
| Ullmann / SCORank 8B (3,699 groups) | 28 | 28 | 26.19±2.06 | 11.32±0.50 | 0.5763±0.0057 |
| Ullmann / Random expectation | 28 | 28 | 16.67 | 12.58 | 0.4435 |

## Published LabelRanking protocol on the Ullmann system

A separate comparison follows the published LabelRanking protocol [19] for the Ullmann data [41] and uses the authors’ four outer folds, all 28 substrate panels and all 18 ligand candidates. Direct transfer uses the frozen primary checkpoints without Ullmann training. Task adaptation starts afresh from the corresponding literature-trained checkpoint in every outer fold, creates a new optimiser and performs 84 updates over the 21 outer-training panels, with a fixed final checkpoint. The seven held-out panels are scored only after training. Each of the three prior-training seeds contributes one out-of-fold prediction for every panel; there is no cross-fold or cross-seed prediction fusion.

The published protocol recommends four ligands per substrate. We refer to the original paper’s plotted “Top1” metric as Hit@4 because it checks whether any of the four recommendations achieves the best measured rank. For each panel, we rank all 18 ligands by measured yield and take the reciprocal of the best experimental rank among the four recommendations. Best-of-four mean reciprocal rank (MRR) averages this value across panels. Original tie-breaking rules (average-rank ties, zero-yield rank 25 and exact candidate matching) are preserved and verified, and the five published baseline prediction files are reused after integrity verification. They use author descriptors and the same 21 outer-training panels, but differ from SCORank in prior training and representation. The comparison follows each method’s published representation and prior-supervision setting.

**Supplementary Table S13. Published-protocol Ullmann comparison using 28 panels, 18 ligands and the authors’ four outer folds.** SCORank uses the primary 3,699-group Qwen3-8B checkpoints; values are means ± sample SD over all three prior-training seeds. Published baselines use the authors’ descriptors and recorded nested selection. Hit@4 is percent, best-of-four MRR is dimensionless and Regret@4 is in yield points. Direct transfer is separated from supervised outer-fold adaptation. Published LabelRanking baselines are GlobalBest (global training-set consensus ranking), RFR (random forest regressor), RFC (random forest classifier), LRRF (label-ranking random forest) and RPC (ranking by pairwise comparison).

| Method / setting | Hit@4 | Best-of-4 MRR | Regret@4 |
| --- | --- | --- | --- |
| SCORank, direct transfer | 41.67±10.31 | 0.5808±0.0688 | 8.70±0.81 |
| SCORank, outer-fold adaptation | 66.67±2.06 | 0.7351±0.0159 | 7.62±0.14 |
| GlobalBest | 39.29 | 0.6039 | 8.63 |
| RFR | 39.29 | 0.5902 | 8.31 |
| RFC | 57.14 | 0.7277 | 5.91 |
| LRRF | 60.71 | 0.7447 | 6.04 |
| RPC | 64.29 | 0.7733 | 5.73 |

Under the authors’ four-fold protocol, adapting SCORank to the outer-training panels raises mean Hit@4 from 41.67% to 66.67%, best-of-four MRR from 0.5808 to 0.7351, and reduces Regret@4 from 8.70 to 7.62. Adapted SCORank has the highest recorded mean Hit@4, while RPC gives the highest MRR (0.7733) and lowest Regret@4 (5.73). These descriptive results concern 28 panels within one Ullmann reaction system; methods have different prior supervision, representations and compute budgets. The panels were examined during exploratory development. For RFC, the published implementation falls back to its initial hyperparameter grid because inner cross-validation ROC-AUC was undefined across all four folds; we report its published-code output unchanged. The accompanying archive contains the fold assignments, out-of-fold predictions, cross-validation warnings and panel-level metrics, including results from the earlier model trained on 1,904 groups.

# Appendix D: Controlled regression and ranking baselines

We evaluated seven prespecified configurations to distinguish the effects of candidate context, supervision and scoring-head architecture. All use the same Qwen3-8B backbone, the same 3,699 training groups, 411 development groups and the matched 568-group comparison, and three independent seeds (20261013, 20261014 and 20261015). Supplementary Table S14 reports all seven configurations. Reported outcomes are predominantly yields alongside a small fraction of other scalar outcomes, retained unchanged.

## Inputs and supervision

The independent yield regressor receives the reaction context and one candidate condition set per prompt. All other candidates and competing options are removed, and each candidate is presented as a standalone single-candidate prompt so that neither its original row number nor its position in the full list is exposed. A shared scalar head predicts the reported outcome divided by 100 using mean squared error (MSE). Candidate losses are averaged within each group before averaging groups. At inference, every supplied candidate is scored independently and sorted by its predicted outcome, without clipping predictions. Reported outcomes are supervision only and never enter the prompt.

The full-context regressor uses the same MSE objective and scalar head but receives the complete candidate context. Best-candidate classification uses cross entropy with a uniform target over all tied highest-outcome candidates. RankNet averages the logistic loss over all strict outcome-preference pairs within each group; exact label ties are excluded, and an all-tied group has zero pairwise loss. Pure ListNet uses cross entropy against the target distribution $p_{\mathrm{i}} = \mathrm{softmax}(\mathrm{y}/10)_{\mathrm{i}}$, without consistency. The controlled SCORank reference adds centred-score consistency with weight 0.5, aligning candidate identities across two shuffled orders with stop-gradient on the first order. The linear-head control changes only the scoring-head architecture in this reference. No auxiliary prediction head or chemical-rule loss is used in any of these seven configurations.

## Training and evaluation

All configurations use two shuffled orders per group, the same group batches and candidate exposure. During training, a maximum of 24 candidates is sampled per group. A common candidate subset that fits both shuffled orders within 8,192 tokens is selected using input identities and encoded lengths only; it does not depend on outcome labels. The independent regressor receives separate single-candidate prompts for these same retained candidates. Development and test evaluation retain every candidate, with a 16,384-token input limit.

LoRA updates the linear projections of text layers 12–35 with rank 64, scaling 128 and dropout 0.05. The shared two-layer head is LayerNorm–Linear($H$,512)–GELU–Dropout(0.1)–Linear(512,1); the linear control is LayerNorm–Dropout(0.1)–Linear($H$,1). LoRA and the active score head are trained jointly with AdamW ($\beta_1 = 0.9$, $\beta_2 = 0.95$, $\epsilon = 10^{-8}$), learning rate $4 \times 10^{-5}$, weight decay 0.01, gradient clipping at 1, cosine decay and 10% warm-up. A group batch of four and four accumulation steps give 16 groups per optimiser update. Every run completes four epochs and 928 updates. Checkpoints, including the initial step, are selected by development five-order Top-3, then lower Regret@3, then earlier update.

Each selected checkpoint is evaluated on all 568 test screening groups. Full-context scores are aligned by candidate identity and averaged over the same five fixed candidate orders before ranking. Single-candidate inputs are invariant to the surrounding list order, so their five order-level rankings coincide. The table reports the mean and sample standard deviation over three separately evaluated seeds, without cross-seed prediction fusion. Group exposure and optimiser updates are matched; token counts and computation are not. Mean training time was 6.07 hours for independent regression and approximately 3.5 hours for the full-context configurations.

**Supplementary Table S14. Seven controlled Qwen3-8B configurations on the same 568 screening groups, with 3,699 training and 411 development groups and the same update budget.** Values are three-seed mean ± sample SD. The controlled SCORank reference remains separate from the primary model.

| Configuration | Top-1 | Top-3 | Regret@1 | Regret@3 | NDCG@3 |
| --- | --- | --- | --- | --- | --- |
| Independent yield regression | 22.30±2.20 | 59.57±1.33 | 25.67±1.15 | 7.51±0.68 | 0.7482±0.0086 |
| Full-context yield regression | 45.83±0.27 | 77.70±0.89 | 11.96±0.22 | 3.04±0.14 | 0.8612±0.0012 |
| Best-candidate classification | 47.12±0.41 | 79.46±1.00 | 11.52±0.47 | 2.94±0.19 | 0.8620±0.0027 |
| RankNet | 45.72±0.20 | 77.11±0.93 | 11.87±0.45 | 3.23±0.13 | 0.8604±0.0021 |
| ListNet only | 47.77±1.06 | 78.87±0.81 | 11.40±0.40 | 2.93±0.15 | 0.8630±0.0011 |
| SCORank controlled reference | 47.77±0.87 | 79.81±0.71 | 11.35±0.15 | 2.86±0.07 | 0.8656±0.0024 |
| SCORank linear head | 47.01±1.23 | 79.58±0.93 | 11.73±0.75 | 3.00±0.05 | 0.8630±0.0021 |

**Supplementary Table S15. Controlled contrasts, first minus second method.** Top-3 differences are percentage points and regret differences are outcome points; brackets give conditional 95% article-clustered bootstrap intervals.

| Contrast | ΔTop-3 [CI] | ΔRegret@3 [CI] |
| --- | --- | --- |
| Full-context yield regression / Independent yield regression | +18.13 [+14.25, +22.22] | −4.47 [−5.56, −3.44] |
| ListNet only / Full-context yield regression | +1.17 [−0.84, +3.22] | −0.10 [−0.40, +0.18] |
| ListNet only / Best-candidate classification | −0.59 [−2.22, +1.04] | 0.00 [−0.27, +0.27] |
| ListNet only / RankNet | +1.76 [−0.12, +3.64] | −0.29 [−0.64, +0.04] |
| SCORank controlled reference / ListNet only | +0.94 [+0.06, +1.86] | −0.08 [−0.27, +0.12] |
| SCORank controlled reference / SCORank linear head | +0.23 [−0.82, +1.27] | −0.14 [−0.37, +0.03] |

Full context improves Top-3 by 18.13 percentage points and reduces Regret@3 by 4.47 relative to independent regression, with paired intervals supporting both differences. The ListNet versus full-context regression intervals include zero; the consistency contrast supports a 0.94-percentage-point Top-3 increase. Other supervised-objective and scoring-head differences remain metric-dependent. The controlled and primary SCORank configurations retain their distinct checkpoint identities and training random-number sequences.

# Appendix E: Atom mapping on established literature benchmarks

## Benchmark scope and metrics

We evaluate Gemini 3.1 Pro and three specialist atom mappers on Golden (1,758 reactions), NatComm (491) and USPTO-3K (3,000). These established literature benchmarks are distributed with SynRXN v1.1.1 (used for this external atom-mapping benchmark; Supplementary Table S18 audits the earlier archived SynRXN v0.0.8 release) [27] and have been used in earlier mapping comparisons [48,49,50]. Deduplication by exact unmapped strings reduces the 5,249 source rows to 4,757 unique inputs. NatComm is contained in Golden, and one NatComm reaction also occurs in USPTO-3K. The complex, patent and typical subsets of NatComm contain 62, 256 and 173 reactions, respectively. Pooled results count each input once, while results for individual collections and NatComm subsets retain source membership.

All four systems predicted atom mappings without access to the reference mappings. For these external benchmarks, we compared predictions with the SynRXN references using the AAMValidator in SynKit 1.5.0. A prediction had to parse successfully, preserve the input reactant and product structures, contain valid atom maps and conserve atoms. Predictions that failed any of these checks counted as errors. We assessed graph equivalence for the reaction centre (RC) and the imaginary transition state (ITS) separately. For both metrics, SynKit enumerated tautomers of the reference (ignore_tautomers=False) and removed atoms whose map labels occurred on only one side of the reaction before constructing the comparison graphs (strip_unbalanced_maps=True). The graph comparisons allowed atom-map renumbering and symmetry-equivalent permutations and ignored differences in bond-stereochemistry serialisation.

## Overall performance and the complex-reaction subset

Gemini 3.1 Pro leads the pooled comparison under both gated metrics (Supplementary Table S16) and leads Gated RC on each source collection (Supplementary Table S17).

On the NatComm complex subset [48,50], Gemini reaches 90.32% Gated RC, compared with 72.58% for GraphormerMapper, the strongest evaluated specialist. Gemini, the general-purpose model included in this external comparison, therefore also leads the evaluated specialist mappers on these complex transformations.

**Supplementary Table S16. Atom mapping on 4,757 unique literature-benchmark reactions.** Entries are counts (percentages); RC and ITS successes require the strict structure gate. Bold marks the highest accuracy in each scoring column.

| System | Structure gate | Gated RC | Gated ITS |
|---|---|---|---|
| Gemini 3.1 Pro | 4,757 (100.00%) | **4,654 (97.83%)** | **4,650 (97.75%)** |
| LocalMapper 202403 | 4,757 (100.00%) | 4,508 (94.77%) | 4,504 (94.68%) |
| GraphormerMapper 1.75 | 4,682 (98.42%) | 4,345 (91.34%) | 4,345 (91.34%) |
| RXNMapper 0.4.3 | 4,754 (99.94%) | 4,339 (91.21%) | 4,336 (91.15%) |

**Supplementary Table S17. Gated RC by source collection and NatComm subset.** Entries are correct counts (percentages); bold marks the best result in each row. NatComm is a subset of Golden; its three indented categories partition NatComm and must not be added to the pooled total.

| Dataset | $n$ | Gemini 3.1 Pro | LocalMapper | GraphormerMapper | RXNMapper |
|---|---|---|---|---|---|
| Golden | 1,758 | **1,671 (95.05%)** | 1,576 (89.65%) | 1,568 (89.19%) | 1,534 (87.26%) |
| NatComm | 491 | **479 (97.56%)** | 459 (93.48%) | 456 (92.87%) | 427 (86.97%) |
| Complex | 62 | **56 (90.32%)** | 44 (70.97%) | 45 (72.58%) | 36 (58.06%) |
| Patent | 256 | 253 (98.83%) | **254 (99.22%)** | 250 (97.66%) | 230 (89.84%) |
| Typical | 173 | **170 (98.27%)** | 161 (93.06%) | 161 (93.06%) | 161 (93.06%) |
| USPTO-3K | 3,000 | **2,984 (99.47%)** | 2,933 (97.77%) | 2,778 (92.60%) | 2,806 (93.53%) |

Predictions were collected by 15 September 2026. The archive includes the unmapped reaction inputs, source row identifiers, predicted mappings, per-reaction scores and software settings. The reference mappings are available from SynRXN v1.1.1. We used RDKit 2026.03.5 for the Gemini predictions and 2026.03.6 for the specialist predictions.

# Appendix F: Resource coverage and reaction-class composition

The resource analysis describes experimental-mode information and transformation composition across the public datasets compared below (matched evaluation counts appear in Supplementary Tables S2–S7).

## Experimental-mode information supplied in compared resources

Supplementary Table S18 compares explicit information about light-driven chemistry, electrochemistry and biocatalysis. A positive mark requires a dedicated field, explicit annotation or defined data subset identifying that mode; enzyme-reaction labels and declared photoredox panels therefore qualify. A mode dash records the absence of a mode identifier in the inspected release, schema or panel definition. Task dashes indicate tasks outside the cited evaluation. These criteria characterise the information directly available to users of each resource.

On 29 October 2026, we inventoried author-distributed files and archived their fields, raw row counts, release identifiers and checksums (Supplementary Table S18). The original SynRXN biochemical sources and the declared PhotoCatDB and LabelRanking photochemical subsets provide mode-specific information. Our earlier RxnOptBench supplies published composition annotations for all three modes [23]; the resource therefore provides a precedent for documenting these experimental settings. The PhotoCatDB entry describes the accessible public schema, author code and recovered views. GraphRetro patent identifiers link to Lowe source procedures, supporting additional procedure recovery from the underlying patent sources.

**Supplementary Table S18. Experimental-mode information supplied in the compared releases and public descriptions.** Counts describe files and raw rows, not globally deduplicated reactions. Positive marks accept dedicated fields, explicit annotations or defined subsets; dashes denote information not supplied in the stated scope. Field inventories and release/source hashes are archived. These information-level negatives do not establish the absence of the underlying chemistry.

| Resource and audited version | Data actually inspected | Supplied mode information and release boundaries |
| --- | --- | --- |
| USPTO structural releases | GraphRetro: all 50,016 rows in three CSV files; LocalMapper: 49,996 mapped-reaction rows; the 3,000-row LocalMapper comparison; all 479,035 rows in three Jin/MIT release files | No dedicated light, electrochemistry or biocatalysis information is supplied by these structural exports. GraphRetro retains patent identifiers, class labels and mapped reaction strings, with an empty middle reaction segment in all rows; LocalMapper 50K contains mapped reactions only. A patent identifier was traced externally to US7928231B2, Example 35, Step 2; this demonstrates source recovery, not a mode field in the released benchmark. Release-wide source-procedure annotation remains incomplete. |
| SynRXN v0.0.8 | All 32 manifest-listed CSV files; 2,519,375 raw data rows across overlapping task tables | Biocatalysis information is supplied through biochemical dataset identities and enzyme/EC-related labels, including EColi, Recon3D, ECREACT and phosphatase data. Dedicated light and applied-current information is not supplied in the inspected schemas. Reaction graphs, mapping/classification targets and selected reagent or source identifiers are retained, but not uniform procedures. Counts include three error-report rows and overlapping task representations; original procedures were not exhaustively reconstructed. |
| PhotoCatDB, accessible public schema and archived author code/views | Five TMAP HTML exports sharing 6,058 visualization rows, 5,996 unique tooltip labels and 210 source-citation strings | The declared photocatalytic resource and photocatalyst categories supply light-specific information. Dedicated electrochemistry and biocatalysis information is not supplied in the inspected PhotoCatDB schema/views. Reaction strings, citations, outcomes and condition components are retained, but not complete per-record procedures. Five referenced XLSX inputs are absent from the archived repository and code-archive directory; the Figshare data release was inaccessible. The reported 26.7K resource scope comes from the publication; the inspected files define the coverage of this entry. |

| Resource and audited version | Data actually inspected | Supplied mode information and release boundaries |
|---|---|---|
| Public panels used by LabelRanking, archived author commit and declared study panels | All 22 shipped dataset files: 15 CSV, six XLS and one CDXML; the original Ullmann workbook, including the 504 rows loaded by the published script (28 substrate groups, 18 ligands) | Declared Ir–Ni and Ru–Ni photoredox panels supply light-specific information. Dedicated applied-current and biocatalysis information is not supplied in the inspected files and panel definitions. Chemical fields include structures, descriptors, conditions and outcomes; the XLS files are nonchemical algorithm benchmarks. NatureHTE and ScienceDark outcome XLSX files are omitted from the archived release. A source Nature workbook was independently recovered, but not all selected memberships and procedures were reconstructed. |
| RxnOptBench, published v1 composition annotations | Published parent-table inventory and experimental-system chart: 552 tables from 232 papers | Published annotations identify 204 photochemical, 79 electrochemical and three biocatalytic tables. All three modes therefore have supplied information. These source-table annotations describe experimental settings in the authors’ earlier resource. |
| RxnScope, fixed condition-test inputs and verified procedure annotations | The 785 condition-test groups, with recorded procedure fields and source-checked mode annotations | Light, electrochemical setup and biocatalytic information are supplied through conditions and annotations. Among the 568 evaluated groups, 160 record illumination (28.2%), 37 record an electrochemical setup (6.5%, including two with illumination) and one records microwave activation (0.2%). Source articles confirm enzyme-catalysed steps in four groups (0.7%), all with recorded illumination. |

## Reaction-class composition under a common graph-edit taxonomy

Supplementary Table S19 compares reaction-class composition using unchanged graph-edit labels across all tasks. The public GraphRetro USPTO-50K test split contains 5,007 rows, which become 5,005 unique reactant–product pairs after within-split deduplication. Deduplicating the union of all four RxnScope test tasks gives 1,135 complete pairs; overlapping task representations are counted once. The 1,135 pairs count distinct reactions across the four task representations. In particular, the 658 accepted reaction pairs for retrosynthesis belong to 568 original product targets.

Reactions forming multiple bond types in one step occur in 259/1,135 RxnScope test reactions (22.82%) and 57/5,005 USPTO-50K test reactions (1.14%). Thus this category has both a larger count and a larger proportion in RxnScope despite its smaller complete-reaction cohort. Both test sets cover all 11 substantive graph-edit categories, in different proportions. The excess of multi-bond-type reactions holds in every task (main-text Fig. 3d): 130/677 condition-test reactions (19.20%), 166/658 forward-prediction and retrosynthesis reactions (25.23%; the two tasks share the same reactant–product pairs) and 168/662 atom-mapping reactions (25.38%). At a finer level, the element pairs joined by newly formed heavy-atom bonds comprise 22 distinct kinds in the RxnScope union (17 in the condition task and 21 in each structural task) versus 12 in the USPTO-50K test release. Twelve kinds (C–Si, C–I, C–Cl, C–Ge, O–Si, N–Si, N–B, O–B, O–P, O–O, S–S and Si–Si) are never formed in the USPTO-50K test release, and 87 RxnScope test reactions form at least one of them; conversely, C–Sn and O–S occur only in USPTO-50K. Element pairs are overlapping bond-element combinations rather than additional reaction classes. C–Ge (three reactions) and five of the 17 condition-task kinds are observed only in automatically mapped reactions, and the comparison concerns the GraphRetro USPTO-50K test release only. Reactions with no heavy-atom bond change are excluded from this category count, while unresolved pairs remain in all reported totals, and the mapping and curation qualifications above also apply to this comparison.

**Supplementary Table S19. Reaction-class composition across original task pools using unchanged graph-edit labels.** Complete pairs are unique reactant–product pairs. Classes counts substantive graph-edit categories (excluding unresolved pairs and reactions with no heavy-atom bond change). Multi-family counts reactions forming new bonds across more than one bond-type family (for example, C–C together with C–N or C–O). Percentages use all complete pairs, including unresolved pairs. Original task units are 5,007 USPTO rows, 3,823 RxnScope forward records, 568 retrosynthesis targets, 662 mapping inputs and 785 condition groups. These original pools precede release curation (3,312 forward records, 570 retrosynthesis targets, 629 atom-mapping pairs and 568 condition groups) and one-to-one question matching for model scoring (3,262/3,218/3,266 forward F0/F0.5/F1 questions, 460 retrosynthesis targets, 572 atom-mapping pairs and 568 condition groups; Supplementary Tables S2–S7); forward and retrosynthesis rows are identical because both tasks share the same 658 reactant–product pairs. The RxnScope union deduplicates across all four test tasks and is not the sum of their original test-question counts. Training and development inputs are excluded.

| Test cohort | Complete pairs | Classes | Multi-family n (%) | Unresolved |
| --- | --- | --- | --- | --- |
| USPTO-50K GraphRetro | 5005 | 11 | 57 (1.1%) | 41 |
| RxnScope forward | 658 | 10 | 166 (25.2%) | 2 |
| RxnScope retrosynthesis | 658 | 10 | 166 (25.2%) | 2 |
| RxnScope atom mapping | 662 | 10 | 168 (25.4%) | 1 |
| RxnScope conditions | 677 | 11 | 130 (19.2%) | 131 |
| RxnScope four-task union | 1135 | 11 | 259 (22.8%) | 133 |

**Supplementary Table S20. Matched four-task test-set composition by reaction class, experimental mode, candidate-pool size and stratified SCORank performance.** Exact counts on the matched evaluated test sets reported in the main text, paired with three-seed SCORank (Qwen3-8B) Top-3 accuracy and Regret@3 across condition subgroups (Top-3 gains over untuned Qwen3-8B in parentheses for the mode and size subgroups). All four enzyme-catalysed groups also belong to the light-driven subgroup, and two groups combine both light-driven and electrochemical activation (so the three mode rows sum to 570 across the 568 groups).

| Reaction class / subgroup | Fwd F0 (3,262) | Retro (460) | AAM (572) | Cond. (568) | SCORank Top-3 / R@3 |
| --- | --- | --- | --- | --- | --- |
| C–C bond formation | 1,397 (42.8%) | 183 (39.8%) | 235 (41.1%) | 204 (35.9%) | 77.8% / 2.42 |
| Multi-bond-type formation | 890 (27.3%) | 101 (22.0%) | 132 (23.1%) | 112 (19.7%) | 79.8% / 3.19 |
| C–N bond formation | 359 (11.0%) | 50 (10.9%) | 67 (11.7%) | 49 (8.6%) | 92.5% / 0.39 |
| Other bond formation | 203 (6.2%) | 52 (11.3%) | 55 (9.6%) | 28 (4.9%) | 92.9% / 0.64 |
| C–O bond formation | 187 (5.7%) | 27 (5.9%) | 30 (5.2%) | 27 (4.8%) | 77.8% / 1.79 |
| Bond cleavage (no new bond) | 62 (1.9%) | 15 (3.3%) | 19 (3.3%) | 13 (2.3%) | 100.0% / 0.00 |
| C–S bond formation | 63 (1.9%) | 8 (1.7%) | 13 (2.3%) | 6 (1.1%) | 100.0% / 0.00 |
| Bond-order changes (all) | 58 (1.8%) | 13 (2.8%) | 14 (2.4%) | 12 (2.1%) | 75.0% / 1.58 |
| C–halogen bond formation | 34 (1.0%) | 6 (1.3%) | 6 (1.0%) | 1 (0.2%) | 100.0% / 0.00 |
| No heavy-atom bond change | 0 | 0 | 0 | 8 (1.4%) | 25.0% / 35.96 |
| Multi-route mixed classes | 0 | 3 (0.7%) | 0 | 0 | — |
| Unresolved | 9 (0.3%) | 2 (0.4%) | 1 (0.2%) | 108 (19.0%) | 76.2% / 3.41 |
| Mode: Light-driven ($N$ = 160) | — | — | — | 160 (28.2%) | 84.4% / 2.61 (+11.9 pp) |
| Mode: Electrochemical ($N$ = 37) | — | — | — | 37 (6.5%) | 69.4% / 5.45 (+15.3 pp) |
| Mode: Thermal / other ($N$ = 373; incl. 1 microwave) | — | — | — | 373 (65.7%) | 79.1% / 2.66 (+11.3 pp) |
| Enzyme-catalysed step (source-confirmed) | — | — | — | 4 (0.7%) | — |
| Candidate-set size: 3–5 | — | — | — | 220 (38.7%) | 91.1% / 1.07 (+2.9 pp) |
| Candidate-set size: 6–10 | — | — | — | 230 (40.5%) | 77.7% / 3.64 (+15.1 pp) |
| Candidate-set size: 11–38 | — | — | — | 118 (20.8%) | 63.3% / 4.58 (+20.9 pp) |

Varied condition fields across the 568 test screening groups (multi-label): catalyst 313 (55.1%), solvent 286 (50.4%), reagent 225 (39.6%), temperature 173 (30.5%), additive 161 (28.3%), ligand 158 (27.8%), reaction time 149 (26.2%), stoichiometry 117 (20.6%), light 75 (13.2%), atmosphere 62 (10.9%), electrochemistry 32 (5.6%), electrolyte 20 (3.5%), pressure 9 (1.6%), stirring 6 (1.1%) and microwave 1 (0.2%). Forward F1 ($N$ = 3,266) contains 207 other bond-formation questions compared with 203 in F0. Counts in all other reaction classes are identical.

## Appendix G: Illustrative 2026 screening-table case studies

**Case 1 — Photochemical C–H alkylation (16 candidates; Top-1 win across all three seeds).** In a 2026 *ACS Catalysis* screening table (DOI: 10.1021/acscatal.6c01980), authors screened 16 conditions for visible-light-driven (blue LEDs, $N_2$, ambient temperature, 24 h) C–H alkylation of 2-phenylpyridine with an α-silylated alkyl bromide, varying catalyst, acid additive, inorganic base and solvent. Seven entries gave 0% NMR yield (including $Fe(acac)_3$, $Cp^*Rh$ and $Pd(OAc)_2$ replacements, $MesCO_2H$, $Ni(PPh_3)Cl_2$, $(p\text{-}MeOC_6H_4)_3P$ and $CH_3CN$ solvent), whereas the optimum—$[RuCl_2(p\text{-}cymene)]_2$ (10 mol%), $(PhO)_2P(O)OH$ (30 mol%), $K_2CO_3$ (2 equiv) in DMA—gave 62% NMR yield (followed by 58% and 57% variants). Across all three training seeds, SCORank (Qwen3-8B) ranks the 62% optimum first (100% Top-1, 0.0 Regret@1), whereas untuned Qwen3-8B misses Top-3 entirely.

**Case 2 — Cu-catalysed asymmetric C–N bond formation (14 candidates; Top-3 hit with a 2-point Top-1 shortfall).** In a 2026 *Nature Communications* screening table (DOI: 10.1038/s41467-026-70053-7), authors varied catalyst, chiral ligand, additive, temperature and reaction time across 14 entries in 1,2-dichloroethane under air. Four conditions cluster tightly near the top (94%, 94%, 92% and 91% isolated yield—the two 94% optima using $Cu(OTf)_2$, a chiral PyBox ligand and DABCO at room temperature for 3 h or −30 °C for 48 h), while the bottom four entries fall to 17–23%. Across all three seeds, SCORank includes a 94%-yield optimum among its first three choices (Regret@3 = 0) while ranking the 92%-yield entry first (Regret@1 = 2.0 percentage points). This case illustrates how a Top-1 miss can coexist with a small yield shortfall.